\documentclass{article}

\usepackage{microtype}
\usepackage{graphicx}
\usepackage{subcaption}
\usepackage{booktabs}
\usepackage{multirow}
\usepackage{float}
\usepackage{xcolor}
\usepackage[hyperfootnotes=false]{hyperref}
\usepackage[preprint]{icml2027}

\usepackage{amsmath}
\usepackage{amssymb}
\usepackage{mathtools}
\usepackage{amsthm}
\usepackage[capitalize,noabbrev]{cleveref}

\theoremstyle{plain}
\newtheorem{theorem}{Theorem}[section]
\newtheorem{proposition}[theorem]{Proposition}
\newtheorem{lemma}[theorem]{Lemma}

\theoremstyle{definition}

\theoremstyle{remark}
\newtheorem{remark}[theorem]{Remark}

\newcommand{\E}{\mathbb{E}}
\newcommand{\R}{\mathbb{R}}
\newcommand{\N}{\mathcal{N}}
\newcommand{\sigmar}{\sigma_r}

\newcommand{\sigdata}{\sigma_{\mathrm{data}}}
\newcommand{\heff}{h_{\mathrm{eff}}}
\newcommand{\deff}{\delta_{\mathrm{eff}}}
\newcommand{\Dpred}{\Delta^*_{\mathrm{pred}}}
\newcommand{\Dobs}{\Delta_{\mathrm{obs}}}
\newcommand{\spred}{s^*_{\mathrm{pred}}}

\newcommand{\ptrack}{p_{\mathrm{track}}}
\newcommand{\ptask}{p_{\mathrm{task}}}

\icmltitlerunning{When Do Pathwise Policy Gradients Beat REINFORCE?}

\AtBeginDocument{\hypersetup{pdfsubject={Preprint}}}

\begin{document}

\twocolumn[
  \icmltitle{When Do Pathwise Policy Gradients Beat REINFORCE?\\
  Smoothing and Support in World Models and Simulators}

  \icmlsetsymbol{equal}{*}

  \begin{icmlauthorlist}
    \icmlauthor{Jie Zhang}{equal,aff1,aff2}
    \icmlauthor{Junye Zou}{equal,aff3}
  \end{icmlauthorlist}

  \icmlaffiliation{aff1}{Changchun Institute of Optics, Fine Mechanics and Physics, Chinese Academy of Sciences, Changchun, China}
  \icmlaffiliation{aff2}{University of Chinese Academy of Sciences, Beijing, China}
  \icmlaffiliation{aff3}{Tsinghua University, Beijing, China. Junye Zou \textless{}zoujy21@mails.tsinghua.edu.cn\textgreater{}}
  \icmlcorrespondingauthor{Jie Zhang}{zhangjie26@mails.ucas.ac.cn}

  \icmlkeywords{First-Order Policy Gradients, Zeroth-Order Policy Gradients, Differentiable World Models, Reference Data, World Models, Model-Based Reinforcement Learning, Smoothing}

  \vskip 0.3in
]

\printAffiliationsAndNotice{\icmlEqualContribution}

\begin{abstract}
Inside a simulator or learned world model, policy gradients are computed either \emph{pathwise} through the dynamics (first-order, FO) or via \emph{score-function} estimators such as REINFORCE and PPO (zeroth-order, ZO). Practice has alternated between them without a mechanistic account. This back-and-forth stays at the surface question of which estimator is better; what often decides success is two underlying conditions: how the objective and dynamics are \textbf{smoothed}, and where the optimizer has \textbf{support}. However, switching estimators often also changes the noise level and the support required, and the resulting differences are then credited to the estimator itself. Starting from these two conditions, we establish three results.
(1)~An imperfect reference induces a spurious local maximum beyond a scale-invariant threshold; sufficient exploration noise removes this barrier equally for noisy FO and ZO, whose expected gradients coincide, while a \emph{mass rule} determines which peak dominates. (2)~Regression world models likewise smooth dynamics, but only within their data coverage, binding both estimators equally. (3)~The estimators diverge in support: without start states near the solution, ZO incurs an exploration cost exponential in task length, whereas FO requires short rollouts anchored near the reference. Pre-registered tests on a 22-parameter pendulum and a 1D contact wall, alongside channel ablations on sparse-reward control and simulated 29-DoF Unitree G1 humanoid get-up, confirm these predictions.
\end{abstract}

\section{Introduction}
\label{sec:intro}

Policy learning inside a simulator or world model relies on either pathwise (first-order, FO) gradients differentiated through the dynamics \citep{xu2022shac,georgiev2025pwm,hafner2020dreamer} or score-function (zeroth-order, ZO) estimators like REINFORCE and PPO \citep{schulman2017proximal} computed from sampled returns. In practice, choices between them have shifted repeatedly. Dreamer moved from pathwise gradients on continuous control \citep{hafner2021dreamerv2} to REINFORCE across all domains \citep{hafner2023dreamerv3}, while PWM and SuperMimic \citep{liao2026supermimic} achieve high efficiency with pathwise gradients: SuperMimic beat a 128-GPU, 7-day PPO tracker \citep{luo2025sonic} in 3 hours on one GPU, using roughly $64\times$ fewer imagined steps within the same model. With reference trajectories, these contrasts become even sharper, as biased references trap analytical gradients where noisy ZO appears more robust. In motion imitation, PPO relies on reference state initialization (RSI; \citealp{peng2018deepmimic}). By contrast, differentiable physics fails with RSI alone and requires demonstration replay \citep{ren2023diffmimic}. Prior studies examine local contact bias \citep{suh2022diffsim} or unconfirmed world-model gradients \citep{dang2026trust}, yet a unified explanation remains missing. This raises a key question: \emph{what mechanisms govern when FO and ZO succeed, and where do they diverge?}

\begin{figure*}[t]
  \centering
\def\GOnePanel{Unitree G1 get-up in simulation (control step)}
\includegraphics[width=.90\textwidth]{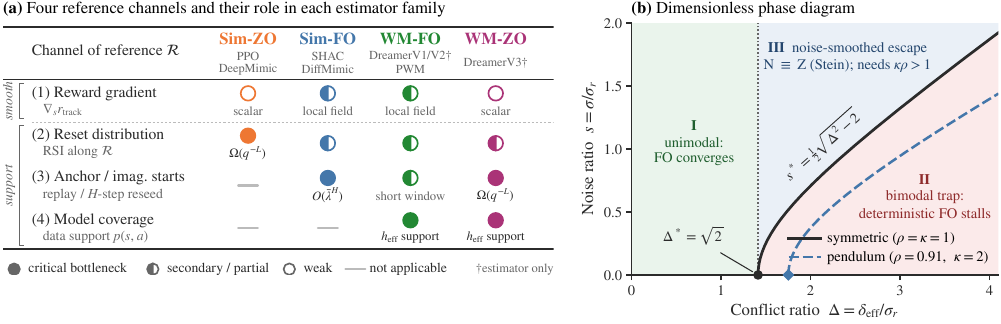}\par
\begingroup
\newcommand{\poseframe}[1]{\includegraphics[width=.111\textwidth,trim=31bp 37bp 24bp 44bp,clip]{figures/g1/t#1.png}}
\newcommand{\stepnum}[1]{\textcolor[HTML]{344D67}{\footnotesize $#1$}}
\setlength{\tabcolsep}{0pt}
\begin{tabular*}{.90\textwidth}{@{\extracolsep{\fill}}cccccccc@{}}
\multicolumn{8}{@{}l}{\small\textbf{(c)}\enspace\GOnePanel}\\
\poseframe{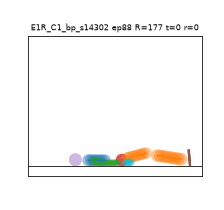}&\poseframe{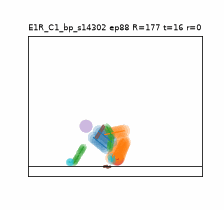}&\poseframe{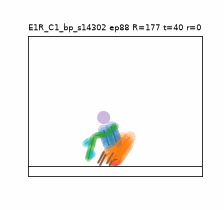}&\poseframe{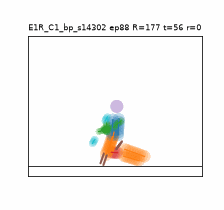}&\poseframe{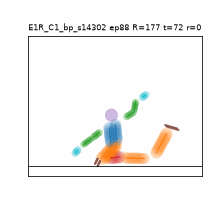}&\poseframe{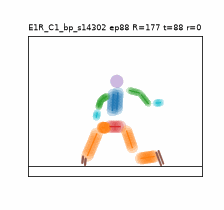}&\poseframe{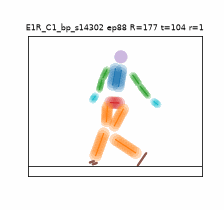}&\poseframe{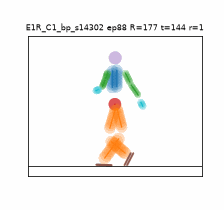}\\
\stepnum{0}&\stepnum{16}&\stepnum{40}&\stepnum{56}&\stepnum{72}&\stepnum{88}&\stepnum{104}&\stepnum{144}
\end{tabular*}
\endgroup

\caption{\textbf{Smoothing and support.} (a) Four reference channels across estimator families. Daggers denote classifications by actor gradient alone. (b) Task and tracking peaks split at $\Delta^*$ and merge under sufficient smoothing. (c) Get-up by the pathwise policy trained with all channels; labels give control steps of 20\,ms (\cref{app:g1}).}
  \label{fig:overview}
\end{figure*}

We argue that debating pathwise versus score-function differentiation targets the wrong cause. By Stein's identity, noisy FO and ZO share the same expected gradient on any smooth objective at matched Gaussian noise, even inside a world model (\cref{eq:stein}). Because differentiation alone does not alter the expected ascent direction, their differences must stem from two other properties. Specifically, practical learning depends on how the landscape is \emph{smoothed} by noise or a regression model, and where finite-sample estimators obtain \emph{support} in state-action space. While these two factors are tightly coupled in from-scratch training, reference-guided control exposes four separable channels across reward shaping, resets, anchoring, and model coverage (\cref{fig:overview}a). Decoupling them resolves the contrasts above and yields three main results:

\textbf{(1) Objective smoothing (Sections~\ref{sec:theory_h3}, \ref{sec:theory_noise}, and~\ref{sec:exp_h3}).}
A biased reference creates a spurious tracking peak beyond a scale-invariant threshold, trapping deterministic FO. Sufficient exploration noise removes this barrier, so escape depends on noise rather than on the estimator. In practice, FO stalls more often because it collapses its own noise without entropy regularization. Even after smoothing, a mass rule decides which peak wins, so noise cannot rescue either estimator when tracking dominates.

\textbf{(2) Model smoothing and coverage (\cref{sec:theory_h2,sec:exp_h2}).}
A regression world model smooths contact dynamics by averaging over unobserved execution noise \citep{suh2022bundled}, but only inside its data coverage. Outside coverage, gradients reflect inductive bias under a model-agnostic error lower bound. Unobserved noise also biases deterministic actions at contact boundaries, which noise-scale conditioning removes. Because both estimators optimize the same model, this coverage limit binds FO and ZO equally.

\textbf{(3) Support asymmetry (\cref{sec:theory_support,sec:exp_h1}).}
FO and ZO truly diverge in where they need support. On sparse-reward tasks, ZO incurs an exponential exploration cost without reference starts in the environment or imagination \citep{agarwal2021theory}. Pathwise methods instead obtain immediate local gradients from tracking rewards or smoothed model heads. However, backpropagation amplifies gradient errors with horizon \citep{ma2024transformer}, so FO needs short anchored rollouts and local coverage.

We validate these predictions via exact tests on a pendulum and a 1D contact wall, and channel ablations on sparse-reward control and simulated Unitree G1 get-up (\cref{fig:overview}c).

\section{Related Work}
\label{sec:related}

\textbf{Policy gradients in world models and simulators.}
Model-based policy learning alternates between pathwise and score-function updates across world models and differentiable simulators. In world models, DreamerV1 \citep{hafner2020dreamer}, DayDreamer \citep{wu2022daydreamer}, PWM \citep{georgiev2025pwm}, SuperMimic \citep{liao2026supermimic}, and XMimic/XSoma \citep{bohlinger2026xmimic} rely on pathwise updates. By contrast, DreamerV2 \citep{hafner2021dreamerv2} mixes both estimators, and DreamerV3 \citep{hafner2023dreamerv3} adopts REINFORCE across all action spaces. In differentiable physics, SHAC \citep{xu2022shac}, DiffMimic \citep{ren2023diffmimic}, \citet{schwarke2025diffsim}, and $\nabla$Mimic \citep{lu2026nablamimic} backpropagate through exact dynamics, with $\nabla$Mimic noting degradation over multi-second horizons. Prior studies also document low-density model exploitation \citep{kurutach2018metrpo}, unconfirmed world-model gradients \citep{dang2026trust}, and humanoid FO distortions requiring targeted corrections \citep{yu2026taming}. In particular, \citet{dang2026trust} found that when actions move along the model's gradient, the simulator delivers $96\%$ of the predicted return change below the median gradient norm, but only $1\%$ above $30\times$ the median. Rather than studying these shifts separately within simulators or world models, we bring both under one mechanistic framework.

\textbf{Smoothing, contact gradients, and hybrid estimators.}
A parallel line of work examines how non-smooth contacts and rugged landscapes affect gradient estimation. \citet{suh2022diffsim} analyzed contact-stiffness bias in FO gradients, while \citet{onoda2026ddcg} found variance control more critical than bias detection. To handle sharp contacts, \citet{suh2022bundled} introduced randomized-smoothing bundled gradients, and \citet{paulus2025hardcontact} smoothed contact separation at the simulator level. On the policy side, \citet{bolland2023continuation} interpreted Gaussian ZO as implicit continuation, whereas hybrid methods blend analytical gradients into PPO \citep{son2023gippo,chang2026wheretolearn}. We unify exploration smoothing via Stein equivalence and a mass rule, and characterize regression world models as coverage-limited bundled smoothers binding both estimators.

\textbf{Support, horizon sensitivity, and reference-guided control.}
Beyond smoothing, policy optimization depends on where learning signals are supported and how reference trajectories guide training. \citet{agarwal2021theory} bounded ZO's sensitivity to distribution mismatch, while \citet{ma2024transformer} showed that world-model pathwise errors amplify exponentially with rollout horizon. In motion imitation, reference-guided trackers highlight retargeting sensitivity mainly for ZO \citep{peng2018deepmimic,liao2025beyondmimic,luo2025sonic,araujo2025retargeting}. Meanwhile, curricula such as JSRL \citep{uchendu2023jsrl} and ILD \citep{chen2022ild} anneal all reference roles jointly. Unifying these mismatch and horizon-sensitivity perspectives, we decouple reference data into four channels to show when biased references trap both estimators (\cref{sec:theory_h3,sec:theory_noise,sec:exp_h3}) and where FO and ZO diverge in support.

\section{Setting: Two Estimators, Two Kinds of Model, Four Reference Channels}
\label{sec:channels}

\begin{figure}[t]
  \centering
  \includegraphics[width=\columnwidth]{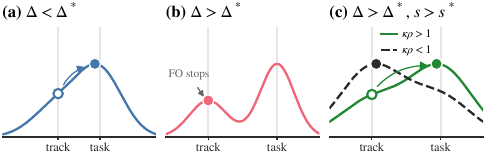}
  \caption{\textbf{The two-hill mechanism} (\cref{eq:bimodal,eq:smoothed_J}; $\rho=0.91$, $\kappa=2$: the pendulum setting with $\sigmar=\ell=0.1$ in \cref{tab:h3_boundaries}). \emph{(a)} One hill: deterministic FO climbs from the tracking solution (open circle) to the task. \emph{(b)} It stops on a spurious tracking peak. \emph{(c)} Noise merges the hills; the result leans to the task iff $\kappa\rho>1$ (dashed: $\kappa=0.6$).}
  \label{fig:concept}
\end{figure}

\textbf{Dynamics, models, and horizon objective.}
Consider a discrete-time Markov decision process with state $s_t \in \R^{d_s}$, action $a_t \in \R^{d_a}$, dynamics $s_{t+1} = f(s_t, a_t, \xi_t)$ with exogenous noise $\xi_t$, task reward $r_{\mathrm{task}}(s_t, a_t)$, discount $\gamma$, and reference sequence $\mathcal{R} = \{s^{\mathrm{ref}}_t\}_{t=0}^{T}$. We use a Gaussian policy $\pi_\theta(a \mid s) = \N(\mu_\theta(s), \sigma^2 I)$, written as $a_t = \mu_\theta(s_t) + \sigma\varepsilon_t$ with $\varepsilon_t \sim \N(0,I)$. Training runs either in the exact simulator $f$ or in a regression world model $\hat{f}_\phi$ fit to replay density $p(s,a)$ with reward head $\hat{r}_\phi$, optionally paired with a learned value head $V_\psi$. In either model, we optimize the $H$-step objective $J_H(\theta;\sigma) \coloneqq \E[\sum_{t=0}^{H-1}\gamma^t r_t + \gamma^H V_\psi(s_H)]$, where $r_t$ is the per-step reward (from the environment or $\hat{r}_\phi$) and full episodes set $H=T$ with $V_\psi \equiv 0$.

\textbf{Estimators and algorithmic families.}
Inside either model, the \textbf{score-function (ZO)} estimator applies likelihood ratios to sampled returns to estimate $\nabla_\theta J_H(\theta;\sigma)$ (REINFORCE, PPO). The \textbf{pathwise (FO)} estimator backpropagates through the dynamics, either deterministically ($\sigma=0$) or along noisy rollouts ($\sigma>0$, noisy FO) inside the expectation. Pairing models with estimators gives four families (\cref{fig:overview}a): \textbf{Sim-ZO} (PPO), \textbf{Sim-FO} (SHAC), \textbf{WM-FO} (actor updates in DreamerV1, DreamerV2 on continuous control, and PWM), and \textbf{WM-ZO} (DreamerV3). We cite these systems solely for their actor-gradient estimator, and use ``ZO'' and ``FO'' without a prefix for both model settings.

\textbf{Four separable channels.}
Prior work typically enables a reference as one bundle, mixing smoothing and support effects. To isolate them, we treat four channels as toggleable components (\cref{fig:overview}a): (1) a \emph{tracking reward} (smoothing), adding $w\,r_{\mathrm{track}}(s_t)$ to $r_{\mathrm{task}}$ with weight $w$ and width $\sigmar$, where $r_{\mathrm{track}}(s_t) = \exp(-\|s_t - s^{\mathrm{ref}}_t\|^2 / \sigmar^2)$ points toward $\mathcal{R}$ outside contact impulses \citep{lu2026nablamimic}; (2) a \emph{reset distribution} (support), replacing the default start $\rho_0$ with $\mu_{\mathrm{RSI}}$ sampled along $\mathcal{R}$; (3) \emph{in-rollout anchoring or imagination starts} (support), resetting deviating simulator rollouts to $\mathcal{R}$ or seeding $H$-step model rollouts near $\mathcal{R}$; and (4) \emph{world-model coverage} (smoothing and support), given by the replay density $p(s,a)$ around $\mathcal{R}$, where regression smoothing holds. Without a critic, $r_{\mathrm{track}}$ is Sim-FO's only dense gradient source. With a learned critic and reference-seeded starts in the simulator, or learned reward and value heads inside coverage for WM-FO, pathwise rollouts still receive local gradients without explicit tracking.

\section{Theory: Two Sources of Smoothing, and Where FO and ZO Diverge}
\label{sec:theory}

We analyze how smoothing (\cref{sec:theory_h3,sec:theory_noise,sec:theory_h2}) and support (\cref{sec:theory_support}) govern FO and ZO under the unified objective above.

\subsection{Task--Tracking Competition and Bimodal Bifurcation}
\label{sec:theory_h3}

We begin where pathwise gradients are known to struggle: slightly inaccurate references (\cref{sec:intro}). Intuitively, an imperfect reference turns the objective into two competing hills, one for tracking and one for the task; when they lie far apart relative to their widths, the valley between them can trap a gradient method on the tracking hill (\cref{fig:concept}).

Suppose a reference trajectory $\mathcal{R}$ contains errors (retargeting artifacts, model mismatch, or noise) so that strictly tracking $\mathcal{R}$ fails to accomplish the underlying task. Let $x \in \R$ denote a one-dimensional \emph{competition coordinate} connecting the pure-tracking solution ($x = 0$) to the nearest task-completing trajectory ($x = \deff \ge 0$), measured in the RMS metric of the tracking kernel. Note that $\deff \le \delta$ (nominal reference noise), since noise components orthogonal to task feasibility do not create conflict. Along this coordinate, the combined objective takes the bimodal Gaussian form:
\begin{equation}
  J(x) = w \exp\!\left(-\frac{x^2}{\sigmar^2}\right) + A \exp\!\left(-\frac{(x - \deff)^2}{\ell^2}\right),
  \label{eq:bimodal}
\end{equation}
where $w, \sigmar$ are the tracking weight and kernel width, and $A, \ell$ are the height and basin width of the task reward around the nearest feasible solution. Define the dimensionless parameters $\Delta \coloneqq \deff/\sigmar$, $\rho \coloneqq \ell/\sigmar$, $\kappa \coloneqq A/w$ and $s \coloneqq \sigma/\sigmar$.

\begin{proposition}[Scale-Invariant Bimodal Bifurcation]
\label[proposition]{prop:bifurcation}
Rescaling $x = \sigmar u$, $J(\sigmar u)/w$ depends solely on $(\Delta, \rho, \kappa)$. For any $(\rho, \kappa) \in \R_+^2$, there exists a unique critical threshold $\Delta^*(\rho, \kappa) > 0$ such that: \textbf{(i)} $J(x)$ is bimodal on $[0,\deff]$, forming a spurious tracking local maximum separated by a barrier from the task peak, iff $\Delta > \Delta^*(\rho,\kappa)$; \textbf{(ii)} deterministic FO gradient ascent from $x=0$ converges to the leftmost local maximum, and therefore stalls on a tracking-side peak short of the task peak iff $\Delta > \Delta^*(\rho,\kappa)$ (when unimodal, it reaches the unique global maximum, which may still sit near $x=0$ if the task mass is too small, reflecting objective misspecification rather than trapping); and \textbf{(iii)} in the symmetric case ($\rho = \kappa = 1$), the threshold is exact: $\Delta^*(1, 1) = \sqrt{2}$.
\end{proposition}
\emph{Proof} in \cref{app:proof_bifurcation} (symmetric bifurcation follows from $J''(\deff/2) = 2(\deff^2/\sigmar^4 - 2/\sigmar^2)e^{-\deff^2/(4\sigmar^2)} > 0 \iff \deff > \sqrt{2}\sigmar$ and two-Gaussian unimodality \citep{robertson1969some,behboodian1970modes,ray2005topography}). Contrary to the common intuition that FO stalls because exponential gradients vanish (which Adam normalizes away), deterministic FO stalls because a \emph{true local maximum} bifurcates once $\Delta > \Delta^*(\rho,\kappa)$ (ranging from $0.905$ to $3.312$ on the grid $\rho \in \{0.5,1,2\}$, $\kappa \in \{0.5,1,2,4\}$; \cref{app:delta_table} in \cref{app:proof_mass}). This yields a sharp \textbf{ratio law}: scaling $\sigmar$ and $\ell$ together shifts the raw failure offset linearly while leaving $\Dobs$ invariant.

\textbf{Beyond one dimension, and why it matters.}
\Cref{prop:bifurcation} is exact along the competition coordinate; in higher dimensions, an optimizer can sometimes detour around a shallow barrier, so $\Delta^*$ serves as the predicted \emph{onset} of noise-free trapping: no start should be trapped below it, while above it trapping becomes possible and increasingly likely as $\Delta$ grows (tested in \cref{sec:exp_h3}). Here pathwise gradients appear to lose to REINFORCE: noise-free FO stops on the spurious peak, whereas REINFORCE samples noisy actions by construction. \Cref{sec:theory_noise} shows that this gap stems from exploration noise rather than from the estimator.

\subsection{Noise Smoothing, Noise Collapse, and the Mass Rule}
\label{sec:theory_noise}

Injecting zero-mean Gaussian exploration noise $\varepsilon \sim \N(0, \sigma^2)$ into the action or parameter coordinate replaces \eqref{eq:bimodal} with the smoothed objective $J_\sigma(x) \coloneqq \E_{\varepsilon}[J(x+\varepsilon)]$. We analyze three consequences in turn: how much noise removes the barrier (\cref{prop:smoothing}), why equal-noise FO and ZO agree in expectation yet diverge through noise dynamics (\cref{eq:stein,lem:collapse}), and which peak wins once the barrier disappears (\cref{thm:mass_rho1,rem:mass}).

\begin{proposition}[Closed-Form Noise Smoothing and Escape Threshold]
\label[proposition]{prop:smoothing}
Convolving \eqref{eq:bimodal} with $\N(0, \sigma^2)$ preserves the bimodal Gaussian family:
\begin{align}
  J_\sigma(x) &= w\frac{\sigmar}{\sqrt{\sigmar^2 + 2\sigma^2}}\exp\!\left(-\frac{x^2}{\sigmar^2 + 2\sigma^2}\right) \nonumber\\
  &\quad + A\frac{\ell}{\sqrt{\ell^2 + 2\sigma^2}}\exp\!\left(-\frac{(x-\deff)^2}{\ell^2 + 2\sigma^2}\right).
  \label{eq:smoothed_J}
\end{align}
Consequently, the spurious tracking maximum disappears if and only if
\begin{equation}
  \frac{\Delta}{\sqrt{1 + 2s^2}} < \Delta^*(\rho_s, \kappa_s),
  \label{eq:s_star_general}
\end{equation}
where $\rho_s = \sqrt{(\rho^2 + 2s^2)/(1+2s^2)}$ and $\kappa_s = \kappa\rho/\rho_s$. In the symmetric case ($\rho = \kappa = 1$), $\rho_s = \kappa_s = 1$ is preserved and the escape threshold has exact closed form:
\begin{equation}
  s^*(\Delta) = \frac{1}{2}\sqrt{\Delta^2 - 2} \quad (\Delta > \sqrt{2}),
  \label{eq:s_star_sym}
\end{equation}
which asymptotes to $\sigma \ge \deff/2$ for large $\Delta$.
\end{proposition}
Geometrically, increasing $\sigma$ broadens both hills until the intervening valley vanishes above $s^*(\Delta)$ (\cref{fig:concept}c).

\textbf{Estimator equivalence at matched noise.}
Once the objective is smoothed to $J_\sigma$, ZO does not escape the trap more easily than FO in expectation. For any smooth $J$ with bounded derivatives and $\varepsilon \sim \N(0, \sigma^2 I)$, exchanging differentiation and expectation and applying Stein's identity (\cref{app:proof_bifurcation}) yields
\begin{equation}
  \nabla_p \E_\varepsilon[J(p+\varepsilon)]
  = \underbrace{\E_\varepsilon[\nabla J(p+\varepsilon)]}_{\text{Noisy FO (N)}}
  = \underbrace{\frac{1}{\sigma^2}\E_\varepsilon[\varepsilon\, J(p+\varepsilon)]}_{\text{Zeroth-Order (Z)}}.
  \label{eq:stein}
\end{equation}
Because \eqref{eq:stein} holds for any objective smooth in the actions, including a learned world model's return, the gap between deterministic FO and noisy ZO at matched noise stems from \emph{objective smoothing} ($J$ vs.\ $J_\sigma$) rather than pathwise versus likelihood-ratio differentiation. Beyond finite-sample variance, what separates the two estimators in practice is how they drive the noise scale $\sigma$:

\begin{lemma}[Noise collapse at a trap]
\label[lemma]{lem:collapse}
If $J_\sigma(x) = \E[J(x + \sigma\odot\varepsilon)]$, $\varepsilon \sim \N(0,I)$, then $\partial_{\sigma_i} J_\sigma = \sigma_i\,\partial^2_{x_i} J_\sigma$, which is negative at any nondegenerate local maximum, e.g.\ a tracking trap with $s < s^*$.
\end{lemma}

Because local curvature is negative at a trap, gradient ascent on the reparameterized noise scale therefore shrinks $\sigma$ near any tracking trap, effectively turning off FO's own smoother and locking in the barrier. Adding an entropy bonus $\beta\log\sigma$ contributes $\beta/\sigma$, which prevents collapse to zero but sets the equilibrium by $\beta$ rather than raising $\hat s$ above $s^*$.

\textbf{When smoothing alone is insufficient.}
Even if noise is maintained above $s^*$, smoothing removes the barrier without deciding which peak dominates: as $\sigma$ grows, the mode of $J_\sigma$ shifts toward the centroid of the two Gaussians weighted by their masses $w\sigmar$ (tracking) and $A\ell$ (task). For equal widths, this determines the annealed endpoint exactly:

\begin{theorem}[Mass rule, equal widths]
\label{thm:mass_rho1}
Let $\rho = 1$, $\kappa \ne 1$. Under gradient ascent on $J_{\sigma(\tau)}$ with any schedule $\sigma(\tau) \ge 0$ ending at $0$, the half-line $\{x : (x - \deff/2)(\kappa - 1) > 0\}$ is invariant and holds a unique local maximum of $J$. Thus from $x = 0$ through a unimodal noise level, ascent ends at the task peak iff $\kappa\rho > 1$; if $\kappa < 1$, no schedule, re-heating included, leaves the tracking side (\cref{app:proof_mass}).
\end{theorem}

\begin{remark}[General widths ($\rho \ne 1$)]
\label[remark]{rem:mass}
When $\rho \ne 1$, $\rho_s$ varies during noise annealing \citep{bolland2023continuation}, so the invariant-midpoint proof does not apply directly. Numerically, the mass comparison $A\ell > w\sigmar$ (i.e.\ $\kappa\rho > 1$) still predicts the annealed endpoint in $33/34$ bimodal configurations off the tie line $\kappa\rho = 1$, including all $14/14$ with $\rho = 1$ (\cref{app:proof_mass}).
\end{remark}

Consequently, exploration noise eliminates barriers but cannot rescue a tracking-dominated objective ($\kappa\rho < 1$), where either estimator remains on the tracking side unless the tracking weight $w$ is reduced (\cref{sec:exp_h3}).

\subsection{World Models as Coverage-Limited Smoothers}
\label{sec:theory_h2}

Whereas \cref{sec:theory_noise} smoothed the objective through exploration noise, a learned world model introduces a second layer of smoothing. This accounts for why learned world models often outperform exact differentiable simulators as gradient sources on contact-rich tasks \citep{georgiev2025pwm,liao2026supermimic}, yet fail sharply away from their training data \citep{dang2026trust,bohlinger2026xmimic}. Intuitively, regression learns conditional averages, averaging smooths sharp dynamics, and averaging holds only where data exist.
Let true dynamics be $s' = f(s, a_{\mathrm{exec}})$, where $a_{\mathrm{exec}} = a_{\mathrm{cmd}} + \xi$ includes unobserved stochasticity $\xi \sim \N(0, \sigdata^2 I)$ (unobserved exploration noise, contact micro-geometry, or latent disturbances). An $L_2$-regression model trained on $(x_i, y_i)$ with $x_i = (s_i, a_{\mathrm{cmd},i})$ approximates $\bar{f}_{\sigdata}(x) \coloneqq \E_\xi[f(s, a_{\mathrm{cmd}}+\xi)] = (f * K_{\sigdata})(x)$, recovering the \emph{bundled dynamics} of \citet{suh2022bundled}. To expose the role of data density $p(x)$ and inductive smoothing $h_0$, we analyze the Nadaraya--Watson kernel regressor $\hat{f}_{n,h_0}(x) = \sum_{i=1}^n K_{h_0}(x-x_i)y_i / \sum_{i=1}^n K_{h_0}(x-x_i)$ with effective bandwidth $\heff = \sqrt{\sigdata^2 + h_0^2}$.

\begin{theorem}[Coverage-Limited Smoothing and Off-Support Lower Bound]
\label{thm:wm}
Let $\{x_i\}_{i=1}^n \stackrel{\mathrm{i.i.d.}}{\sim} p$ on $\R^d$ with $y_i = f(x_i + \xi_i)$, $\xi_i \sim \N(0, \sigdata^2 I)$, $f$ Lipschitz and bounded, Gaussian kernel $K_{h_0}$, and smooth $p$ with bounded derivatives. (For simplicity $\xi_i$ acts on all coordinates; if it acts only on actions, $\heff$ applies along actions and $h_0$ along states.)
\textbf{(i) Inside support} ($p(x) \ge p_{\min} > 0$)\textbf{.} The population target $m_{h_0}(x) = (K_{h_0}*(p\bar{f}_{\sigdata}))/(K_{h_0}*p)$ satisfies
\begin{equation}
  \begin{aligned}\nabla m_{h_0}(x) &= \nabla(f * K_{\heff})(x) + O(h_0^4)\\ &\quad + h_0^2\,\nabla\!\Big(\nabla\log p^{\top}\,\nabla(f * K_{\heff})\Big)(x),\end{aligned}
  \label{eq:nw_grad_bias}
\end{equation}
with finite-sample error $O(1/\sqrt{n\,p(x)\,h_0^{d+2}})$; where $p$ is locally constant over a few kernel widths, the bias vanishes and $\nabla\hat{f}$ tracks $\nabla(f*K_{\heff})$ with $\heff = \sqrt{\sigdata^2 + h_0^2}$.
\textbf{(ii) Off support (model-agnostic).} If $\mathrm{supp}\,p \subseteq S$ and $\mathrm{dist}(x,S) = \delta$, every $n$-sample estimator of $\nabla\bar f_{\sigdata}(x)$ errs by at least $\tfrac{L}{6}(1-4\tau)(1-n\tau)$ for some $L$-Lipschitz $f$, where $\tau = \mathbb{P}(\|\xi\| > \delta/4)$, so off-support gradients reflect inductive bias.
\textbf{(iii) Contact-boundary mismatch.} For $f(z)=\max(0,z)$ ($z=x+u$), unobserved $\sigdata>0$ yields $\bar{f}_{\sigdata}(0) = \sigdata/\sqrt{2\pi} > 0$, pushing a deterministic policy targeting $y^* \in (0, \bar{f}_{\sigdata}(0))$ into the wall ($u^* < 0$), where truly $f(0,u^*)=0 \ne y^*$.
\end{theorem}
\emph{Proof} in \cref{app:proof_wm}. While part (i) uses kernel regression for density bias, part (ii) is model-agnostic and holds for any neural or transformer world model: off support, samples cannot distinguish dynamics with different slopes. \Cref{thm:wm} yields three predictions: unobserved noise scales $\heff$ as $\sqrt{\sigdata^2+h_0^2}$ whereas observed noise keeps $\heff \approx h_0$; accuracy and gradient confirmation collapse in uncovered contact zones; and conditioning $\hat{f}_\phi(s, a_{\mathrm{cmd}}, \sigma)$ on noise scale and querying $\sigma = 0$ removes the Jensen contact bias that otherwise pushes deterministic commands into a contact wall.

\textbf{Two estimators in a given model.}
Inside a fixed $\hat f_\phi$ at matched policy noise and smooth return, WM-FO and WM-ZO share both the coverage limit of \cref{thm:wm} and the expected gradient of \cref{eq:stein} (separately trained agents can still diverge in data, models, and noise). Since smoothing and coverage constrain both equally, their structural divergence must lie in support.

\subsection{Support: Reset Mismatch vs.\ Gradient-Chain Sensitivity}
\label{sec:theory_support}

The two estimators have dual support needs: ZO's search cost can grow as $q^{-L}$ in task length, requiring start-state support, whereas FO's gradient error can grow as $\bar\lambda^H$ in horizon length, requiring short windows near the reference and, in a world model, local coverage.

\begin{proposition}[Reset Mismatch vs.\ Gradient-Chain Sensitivity]
\label[proposition]{prop:rsi}
In a length-$L$ chain task requiring staying within radius $\epsilon$ of a feasible reference $\mathcal{R}$ at every step:
\textbf{(i) ZO exploration.} From default start $\rho_0$, an exploratory policy staying in the tube with per-step probability at most $q<1$ first reaches the task region only after $\Omega(q^{-L})$ episodes in expectation, and the distribution-mismatch coefficient $\|d^{\pi^*}_{\rho_0}/\rho_0\|_\infty$ of \citet{agarwal2021theory} is unbounded; uniform RSI over $\mathcal{R}$ lowers it to at most $L{+}1$ (states aggregated into $\epsilon$-cells along $\mathcal{R}$).
\textbf{(ii) FO local signal and sensitivity.} Under dense $r_{\mathrm{track}}$ with $\deff < \Delta^*\sigmar$, $\partial r_1/\partial a_0 \ne 0$ whenever $(s_1 - s^{\mathrm{ref}}_1)^\top \partial f/\partial a_0 \ne 0$, with no terminal discovery. Yet if closed-loop Jacobians have norm $\le \bar\lambda$, a critic-gradient error $\epsilon_V$ at $s_H$ shifts the $H$-step pathwise gradient by up to $\gamma^H\epsilon_V L_aL_\theta(\bar\lambda^H - 1)/(\bar\lambda - 1)$ ($L_a, L_\theta$ bound $\|\partial f/\partial a\|, \|\partial\pi_\theta/\partial\theta\|$), a tight bound requiring short windows near $\mathcal{R}$.
\end{proposition}
\emph{Proof} in \cref{app:proof_rsi}, part (ii) following \citet{ma2024transformer}.

\textbf{Inside a learned model.}
Imagination starts near $\mathcal{R}$ play a dual role: they act as virtual RSI for WM-ZO (part (i)) and anchor short $H$-step windows for WM-FO (part (ii)), while environment resets matter only through the coverage they add. Moreover, the local gradient field in part (ii) need not come from $r_{\mathrm{track}}$: learned reward and value heads are regressors, so by \cref{thm:wm} they smooth even a sparse reward inside coverage and supply a pathwise direction where the true reward has zero derivative (\cref{sec:exp_h1}; \cref{fig:overview}a).

\textbf{Implications.}
Because part (i) governs initial reward discovery while smoothed heads still guide FO inside coverage, removing reference starts should impair WM-ZO more than WM-FO, whereas removing tracking leaves WM-FO viable. The same asymmetry explains motion imitation, where score-function trackers rely on reference resets while pathwise trackers keep rollouts anchored near the demonstration.

\section{Experiments}
\label{sec:exp}

\subsection{Experimental Hierarchy and Protocols}
\label{sec:exp_setup}

We test the predictions of \cref{sec:theory} across two tiers, moving from zero-free-parameter falsification checks to multi-step sparse-reward and humanoid control.
\textbf{Exact tests (pre-registered, CPU):} (i) a 22-parameter gated feedforward+PD torque-limited pendulum swing-up ($u_{\max}=0.4\,mgl$, $T=250$) for \cref{prop:bifurcation,prop:smoothing}, \cref{eq:stein}, \cref{thm:mass_rho1}, and \cref{rem:mass}; (ii) a 1D contact wall $f(x,u)=\max(0,x+u)$ across kernel and MLP regressors for \cref{thm:wm}.
\textbf{Multi-step tests.} We use MJX for CartPole, BallInCup, and Pendulum \citep{zakka2025mujocoplayground}, together with a simulated Unitree G1 rising from a supine pose (960 training iterations, six paired seeds per condition). Each 300-step episode awards one point per upright step and succeeds with at least 59 upright steps; a seed passes when its 100-episode deterministic mean reaches $58.5$ (30\% of the reference return). Full protocols and interquartile mean (IQM) returns \citep{agarwal2021rliable} appear in \cref{app:protocols,app:g1}.

\subsection{Traps, Noise Escape, and the Mass Rule on a 22-Parameter Pendulum}
\label{sec:exp_h3}

We test the three predictions of \cref{sec:theory_h3,sec:theory_noise} on the 22-parameter pendulum, whose reference swings up cleanly before being biased by $\delta_{\mathrm{bias}}$ near the top. For each setting, we fit \eqref{eq:bimodal} to the measured landscape, compute $\Dpred$ and $\spred$ with no free parameters, initialize each optimizer near the tracking solution, and record whether it remains there (\textbf{trapped}) or completes the task (\textbf{S}; \cref{app:pendulum_protocol}).

\begin{figure*}[t]
  \centering
  \includegraphics[width=\textwidth]{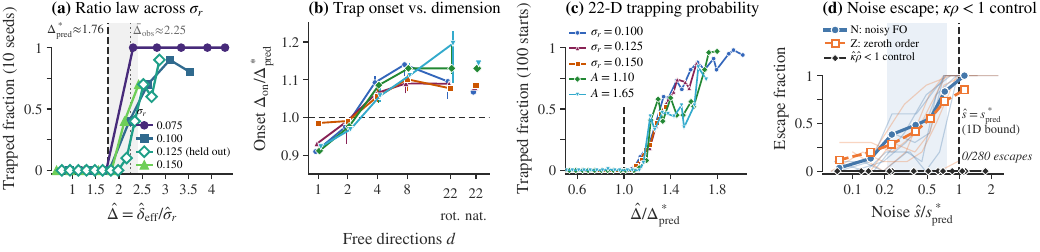}
  \caption{\textbf{The three predictions on the 22-parameter pendulum.} \emph{(a)} Ratio law: with $(\sigmar,\ell)$ scaled together, deterministic-FO trapping curves (10 seeds; $\sigmar=0.125$ held out) collapse onto one ratio $\hat{\Delta}$. \emph{(b)} Trap onset: first trapped start vs.\ free directions $d$ (100 starts per cell; median and range over three random subspaces; nat.: native coordinates). \emph{(c)} Trapped fraction in the native 22-D space. \emph{(d)} Noise escape under noisy FO (N) and ZO (Z); shaded: range of $\hat{s}_{50}$; black: mass-rule control cells with $\hat{\kappa}\hat{\rho} < 1$.}
  \label{fig:h3_phase}
\end{figure*}

\textbf{When does a trap appear?}
\cref{prop:bifurcation} predicts that only the ratio $\Delta = \deff/\sigmar$ governs trapping, and that $\Delta^*(\rho,\kappa)$ marks where deterministic FO begins to stall. Doubling the tracking width doubles the failing bias ($0.18 \to 0.37$\,rad), yet in units of $\hat{\Delta}$ the trapping curves collapse onto one another (\cref{fig:h3_phase}a), confirming the ratio law. Restricting Adam to $d$ free directions (\cref{app:dimsweep}) isolates the role of dimension: at $d=1$, trapping switches on as a sharp step at $0.91$--$0.99\,\Dpred$, matching the 1D theory; with all 22 directions free, the first trap appears slightly later ($1.07$--$1.14\,\Dpred$) and the trapped fraction then rises gradually (\cref{fig:h3_phase}b and \ref{fig:h3_phase}c), with all pre-registered 10-seed boundaries falling on this rising segment (held-out $4/4$; \cref{tab:h3_boundaries}). \textbf{The ratio $\hat{\Delta}$ predicts where trapping begins: a sharp step in 1D, a stable onset in 22D.}

\textbf{Can noise remove the trap, and does the estimator matter?}
\cref{prop:smoothing} predicts that noise above $s^*(\Delta)$ removes the spurious peak, while Stein's identity (\cref{eq:stein}) predicts that noisy FO (\textbf{N}) and ZO (\textbf{Z}) share the same expected gradient at equal noise. Increasing noise moves all six trapped cells from $\le 1/10$ to $10/10$ S under N (\cref{fig:h3_phase}d; $6/6$ pre-registered, $4/4$ unseen), at lower noise than the conservative 1D bound. N and Z match closely: their initial gradients achieve a median cosine similarity of $0.98$ (vs.\ $0.97$ for Z against Z), and their outcomes agree within two seeds on $92.9\%$ of all 56 test points. \textbf{Noise, not the estimator, decides escape.} At a reference trap, comparing FO with ZO therefore confounds the estimator with its noise scale, especially since pathwise noise collapses without entropy (\cref{lem:collapse} and \cref{sec:exp_h1}).

\textbf{Once smoothed, does the optimizer reach the task?}
The mass rule (\cref{thm:mass_rho1,rem:mass}) predicts task completion only when $\kappa\rho > 1$. On the two cells with $\hat{\kappa}\hat{\rho} < 1$, neither N nor Z completes the task at any of seven noise levels, even above $\spred$ ($0/280$; black curve in \cref{fig:h3_phase}d; \cref{tab:h3_boundaries}). \textbf{Noise removes a trap, but cannot rescue a reference whose tracking hill carries more mass.}

\subsection{World Models Smooth Only Inside Coverage}
\label{sec:exp_h2}

Turning to the learned model as the second smoother, we test \cref{thm:wm} on the 1D contact wall with Nadaraya--Watson ($h_k=0.05$) and $2\times64$ ReLU and SiLU MLPs ($N=20{,}000$, 5 seeds). Models are trained either on the command $u_{\mathrm{cmd}}$ while the simulator executes $u_{\mathrm{cmd}}+\xi$ (\textbf{Model-Hidden}) or on the executed action itself (\textbf{Model-Obs}), under five coverage distributions: full domain (\textbf{U}), a gap across contact ($z\in[-0.4, 0.4]$, \textbf{Gap-C}), one-sided contact extrapolation ($z \le 0$, \textbf{Edge}), a linear-region gap control ($z\in[0.3, 1.2]$, \textbf{Gap-L}), and skewed density $p(z)\propto e^{-2z}$ (\textbf{S}).

\begin{figure}[tb]
  \centering
  \includegraphics[width=0.74\columnwidth]{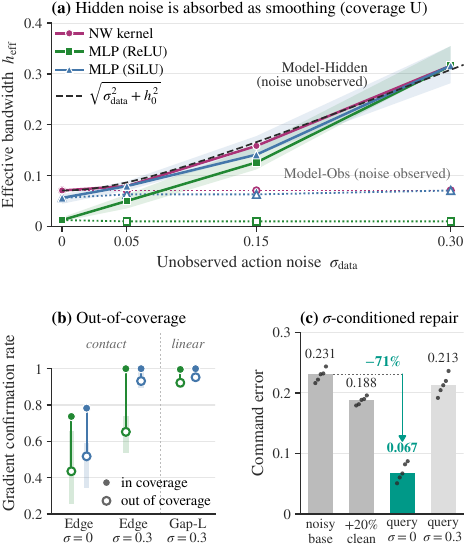}
  \caption{\textbf{World models act as coverage-limited smoothers.} \emph{(a)}~Unobserved noise smooths: $\heff \approx \sqrt{\sigdata^2+h_0^2}$ (Model-Hidden; Model-Obs flat). \emph{(b)}~Gradient confirmation collapses when extrapolating into contact (Edge), not in the linear-gap control (Gap-L). \emph{(c)}~Noise-scale conditioning cuts command error by $71\%$.}
  \label{fig:h2_wall}
\end{figure}

\cref{fig:h2_wall} and \cref{tab:h2_wall} (\cref{app:extra_results}) confirm all three parts of \cref{thm:wm}. (1) \textbf{Hidden noise smooths:} under Model-Hidden, $\heff$ tracks $\sqrt{\sigdata^2+h_0^2}$ across all three regressors (passing pre-registered checks), whereas Model-Obs remains flat near $h_0$ (\cref{fig:h2_wall}a). (2) \textbf{Smoothing fails off support:} extrapolating into contact (Edge) inflates MSE by at least $90\times$ and drops MLP gradient confirmation by $26$--$31$\,pp at $\sigdata=0$, whereas the linear-gap control (Gap-L) loses at most $9.6$\,pp (\cref{fig:h2_wall}b). This explains why large world-model gradients are rarely confirmed by the simulator \citep{dang2026trust}: such gradients arise where models extrapolate beyond support, especially into contact. (3) \textbf{Density bias:} on the skewed distribution S, NW shows zero bias on the dense side versus $-0.144$ on the sparse side, matching \eqref{eq:nw_grad_bias}. (4) \textbf{Contact mismatch and repair:} at $\sigdata=0.30$, an MLP-SiLU model pushes a command targeting $y^*=0.05$ into the wall (median error $0.231$). Adding $20\%$ clean data helps little ($0.188$), whereas conditioning on noise scale and querying $\sigma=0$ cuts command error by \textbf{71\%} to \textbf{0.067} (querying $\sigma=0.30$ restores $0.213$; \cref{fig:h2_wall}c).

\begin{figure*}[t]
  \centering
  \includegraphics[width=\textwidth]{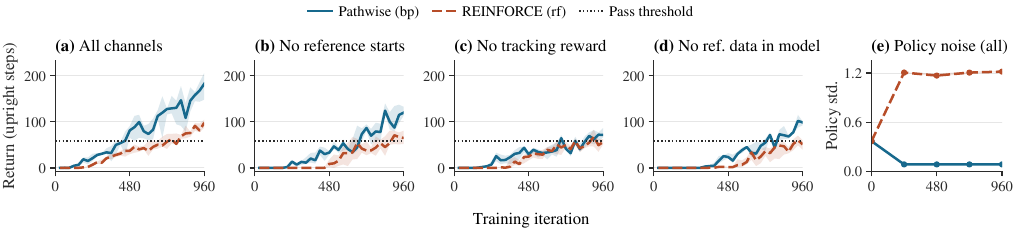}
  \caption{\textbf{Simulated Unitree G1 get-up: learning curves.} Medians over six paired seeds; bands: interquartile range; dotted: pass threshold. \emph{(a)}~All reference channels. \emph{(b--d)}~One channel removed. \emph{(e)}~Mean policy standard deviation across joints with all channels. With no channel, both estimators stay at zero return (\cref{tab:g1}). Behavior snapshots: \cref{fig:g1snap}.}
  \label{fig:g1curves}
\end{figure*}

\subsection{Channel Ablation: Support Asymmetry}
\label{sec:exp_h1}

Finally, we test the support asymmetry and shared coverage predictions of \cref{thm:wm}, \cref{prop:rsi}, and \cref{lem:collapse} by training pathwise (bp, FO) and REINFORCE (rf, ZO) agents separately with paired seeds and matched world-model and critic architectures (\cref{tab:estimators,tab:g1}). Each arm uses its standard actor recipe (bootstrapped pathwise gradients for bp; DreamerV3-style $\lambda$-returns, value baseline, percentile return normalization, and entropy regularization for rf). We toggle three reference channels independently and evaluate from default initial states; exact-simulator controls appear in \cref{tab:h1_ablation}.

\begin{table}[t]
\centering
\caption{\textbf{Low-dimensional tasks.} Seed pass counts by tracking reward (Rew), reference starts (Anc) and coverage (Cov). RSI is off. Sim uses exact dynamics and a learned critic, with reference data used only for starts. Dashes mark untested cells.}
\label{tab:estimators}
\vskip 0.06in
\resizebox{\columnwidth}{!}{%
\begin{tabular}{@{}cccc|cc|cc|cc@{}}
\toprule
\multicolumn{4}{c|}{\textbf{Switches}} & \multicolumn{2}{c|}{\textbf{CartPole}} & \multicolumn{2}{c|}{\textbf{BallInCup}} & \multicolumn{2}{c}{\textbf{Pendulum}} \\
Rew & Anc & Cov & Model & bp & rf & bp & rf & bp & rf \\
\midrule
$\times$ & $\times$ & $\times$ & WM & 1/8 & 0/8 & 3/5 & 2/5 & 5/6 & 4/6 \\
$\checkmark$ & $\checkmark$ & $\checkmark$ & WM & 8/8 & 7/8 & 5/5 & 3/5 & 6/6 & 6/6 \\
$\checkmark$ & $\times$ & $\checkmark$ & WM & 5/8 & 0/8 & --- & --- & --- & --- \\
$\times$ & $\checkmark$ & $\checkmark$ & WM & 6/8 & 2/8 & 4/5 & 3/5 & 6/6 & 5/6 \\
$\times$ & $\checkmark$ & $\checkmark$ & Sim & 8/8 & 6/8 & 3/4 & 2/4 & 6/6 & 6/6 \\
\bottomrule
\end{tabular}%
}
\vskip -0.05in
\end{table}

\begin{table}[t]
\centering
\caption{\textbf{Simulated Unitree G1 get-up.} Passing seeds and mean episode success at iteration 960. The last three rows each remove one channel. Reference starts apply only to imagination.}
\label{tab:g1}
\vskip 0.06in
\small\setlength{\tabcolsep}{4.5pt}
\begin{tabular}{@{}l|cc|cc@{}}
\toprule
\multirow{2}{*}{\textbf{Reference channels}} & \multicolumn{2}{c|}{\textbf{Seeds passing}} & \multicolumn{2}{c}{\textbf{Success (\%)}}\\
 & bp & rf & bp & rf\\
\midrule
None & 0/6 & 0/6 & 0.0 & 0.0\\
All & 6/6 & 6/6 & 95.0 & 82.5\\
No reference starts & 6/6 & 3/6 & 83.8 & 55.5\\
No tracking reward & 5/6 & 3/6 & 61.7 & 46.2\\
No ref.\ data for WM & 6/6 & 2/6 & 81.3 & 41.2\\
\bottomrule
\end{tabular}
\vskip -0.05in
\end{table}

\textbf{Simulated humanoid get-up.}
With all three channels active, both estimators solve Unitree G1 get-up on every seed (\cref{tab:g1} and \cref{fig:g1curves}a), with pathwise gradients reaching higher return (173 vs.\ 96 upright steps, one-sided $p=0.016$); with no channel, neither passes. Pass counts on Unitree G1 therefore separate the two estimators only once a channel is removed.

\textbf{Reference starts.}
Removing reference-seeded imagination impairs initial reward discovery most severely for REINFORCE (\cref{prop:rsi}(i)). Across CartPole and Unitree G1, REINFORCE falls from $13/14$ to $3/14$ passing runs ($p=0.001$), versus $14/14$ to $11/14$ for pathwise gradients: on CartPole, where both start near ceiling, REINFORCE collapses to $0/8$ while pathwise holds $5/8$ (\cref{tab:estimators}); on Unitree G1, episode success drops by $27.0$\,pp for REINFORCE versus $11.2$\,pp for pathwise (\cref{tab:g1} and \cref{fig:g1curves}b; \cref{app:g1}).

\textbf{Tracking reward.}
Without explicit tracking, pathwise gradients still pass $21/25$ runs across all four tasks versus $13/25$ for REINFORCE ($p=0.024$), and likewise pass $17/18$ low-dimensional runs in the exact simulator with a learned critic (\cref{tab:estimators,tab:g1}), although on Unitree G1 the median curves stay close (\cref{fig:g1curves}c). Inside data coverage, learned reward and value heads act as smooth regressors (\cref{thm:wm} and \cref{sec:theory_support}) and supply a local gradient field without $r_{\mathrm{track}}$.

\textbf{Model coverage.}
Removing reference transitions from world-model training raises prediction error near the reference by $1.5\times$ and roughly halves mean return symmetrically for both estimators ($-46\%$ for bp, $-47\%$ for rf; both $p \le 0.031$), confirming that coverage constrains both alike (\cref{thm:wm}). REINFORCE falls to $2/6$ passing seeds while pathwise stays at $6/6$ (\cref{fig:g1curves}d) because the all-channel pathwise baseline starts much further above the $58.5$ pass threshold (\cref{app:g1}).

\textbf{Exploration.}
Without entropy regularization, pathwise policy noise collapses from $0.37$ to its floor of $0.08$ (\cref{lem:collapse}), whereas entropy-regularized REINFORCE rises to $1.22$ (\cref{fig:g1curves}e).

\textbf{Simulator controls.}
On CartPole, PPO requires RSI ($0/3$ without vs.\ $3/3$ with), whereas SHAC with RSI disabled is instead rescued by in-rollout anchoring ($0/3$ to $2/3$; \cref{tab:h1_ablation}). \textbf{Within one task, this reproduces the DeepMimic--DiffMimic asymmetry of \cref{sec:intro}: without start-state resets, ZO fails completely, whereas FO can instead rely on short windows anchored near the reference (\cref{prop:rsi}).}

\section{Conclusion and Scope}
\label{sec:conclusion}

Whether pathwise (FO) or score-function (ZO) policy gradients succeed depends less on the estimator itself than on \textbf{smoothing} and \textbf{support}. Under an imperfect reference, $\Delta^*$, $s^*$, Stein's identity, and the mass rule govern trapping and escape across both estimators, while regression world models add a second smoothing layer bounded by data coverage. The estimators diverge in support: ZO requires start states near the solution, whereas FO requires short anchored windows and local model coverage. Ablations on sparse-reward control and simulated humanoid get-up confirm these predictions. Together, our findings explain why PPO relies on reference resets, differentiable physics requires demonstration replay, and world-model gradients lose confirmation off support.

\textbf{Scope and limitations.}
(1) Our bifurcation analysis is exact along the one-dimensional competition coordinate; in higher dimensions, $\Delta^*$ predicts the onset of trapping rather than the full trapped-fraction curve above it, and the mass rule is proved exact for equal widths ($\rho = 1$).
(2) The density-bias analysis assumes kernel regression and directly measures effective bandwidth on the 1D contact wall; on the humanoid task we verify coverage through model prediction error and downstream control rather than direct gradient alignment.
(3) The high-dimensional evaluation covers one simulated humanoid get-up task with six paired seeds per condition; extending these controlled ablations to broader locomotion, manipulation, and sim-to-real settings remains future work.

\section*{AI Use Statement}
Under the direct supervision of the authors, large language models assisted with literature review, \LaTeX{} typesetting and language polishing, and drafting of experiment-automation scripts. All theoretical propositions, mathematical proofs, experimental designs, code execution and the final manuscript were independently checked and verified by the authors, who take full responsibility for the content of this paper.

\section*{Impact Statement}
This paper presents foundational theoretical and empirical analysis of first-order and zeroth-order policy gradient algorithms in simulators and learned world models. By clarifying when reference-guided FO and ZO training succeeds or stalls, our analysis may help practitioners avoid wasted GPU compute and energy when training control policies. While advances in control and robot learning carry standard dual-use considerations, we do not identify specific novel societal risks beyond those well established in machine learning and robotics.

\bibliography{references}
\bibliographystyle{icml2027}

\newpage
\appendix
\onecolumn
\raggedbottom

\section{Complete Theoretical Proofs and Numerical Tables}
\label{app:proofs}

\subsection{Proofs of Propositions~\ref{prop:bifurcation} and~\ref{prop:smoothing}, Stein's Identity, and Lemma~\ref{lem:collapse}}
\label{app:proof_bifurcation}

\begin{proof}[Proof of Proposition~\ref{prop:bifurcation}]
Substituting $x = \sigmar u$ into \eqref{eq:bimodal} gives
\[
  \tilde{J}(u) \coloneqq \frac{J(\sigmar u)}{w}
  = \exp(-u^2) + \kappa \exp\!\left(-\frac{(u - \Delta)^2}{\rho^2}\right),
\]
which depends exclusively on the dimensionless triple $(\Delta, \rho, \kappa)$, establishing scale invariance (the ratio law).
Differentiating with respect to $u$:
\[
  \tilde{J}'(u) = -2u\,e^{-u^2} - \frac{2\kappa}{\rho^2}(u-\Delta)\,e^{-(u-\Delta)^2/\rho^2}.
\]
Clearly $\tilde{J}'(u) > 0$ for all $u \le 0$ and $\tilde{J}'(u) < 0$ for all $u \ge \Delta$, so all stationary points lie in the open interval $(0, \Delta)$.
In particular, $\tilde{J}'(0) = \frac{2\kappa\Delta}{\rho^2} e^{-\Delta^2/\rho^2} > 0$.
By the classical two-component normal-mixture unimodality theorem \citep{robertson1969some,behboodian1970modes,ray2005topography}, a positive linear combination of two univariate Gaussian densities has either one mode (1 zero of $\tilde{J}'$) or two modes separated by a single local minimum (3 zeros of $\tilde{J}'$), and transitions monotonically from unimodal to bimodal at a unique critical separation $\Delta^*(\rho,\kappa) > 0$.
Deterministic gradient ascent starting from $u=0$ moves strictly rightward ($\tilde{J}'(0)>0$) and converges to the leftmost local maximum; hence it stops at a tracking-side mode short of the task mode iff $\tilde{J}$ is bimodal ($\Delta > \Delta^*(\rho,\kappa)$), and otherwise reaches the single global maximum. We also confirmed numerically that, on every $(\rho,\kappa)$ of \cref{app:delta_table}, the bimodal set in $\Delta$ is exactly $(\Delta^*,\infty)$.

In the symmetric case $\rho = \kappa = 1$, $\tilde{J}(u) = e^{-u^2} + e^{-(u-\Delta)^2}$ is even around $u = \Delta/2$.
Its second derivative at the midpoint is
\[
  \tilde{J}''(\Delta/2) = 2\left.\frac{d^2}{dv^2}e^{-v^2}\right|_{v=\Delta/2}
  = 2(4(\Delta/2)^2 - 2)\,e^{-\Delta^2/4}
  = 2(\Delta^2 - 2)\,e^{-\Delta^2/4}.
\]
Thus $u = \Delta/2$ transitions from a local maximum ($\tilde{J}''<0$, unimodal) to a local minimum ($\tilde{J}''>0$, bimodal) at the exact critical threshold $\Delta^*(1,1) = \sqrt{2}$.
\end{proof}

\begin{proof}[Proof of Proposition~\ref{prop:smoothing}]
For any Gaussian kernel $g(u; \mu, v) = \exp(-(u-\mu)^2/v)$ and $\varepsilon \sim \N(0, \sigma^2)$, completing the square in the Gaussian integral yields
\begin{align*}
  \E_\varepsilon\!\left[\exp\!\left(-\frac{(x + \varepsilon - \mu)^2}{v}\right)\right]
  &= \frac{1}{\sqrt{2\pi\sigma^2}} \int_{-\infty}^{\infty} \exp\!\left(-\frac{(x - \mu + \varepsilon)^2}{v} - \frac{\varepsilon^2}{2\sigma^2}\right) d\varepsilon \\
  &= \sqrt{\frac{v}{v + 2\sigma^2}}\,\exp\!\left(-\frac{(x-\mu)^2}{v + 2\sigma^2}\right).
\end{align*}
Applying this identity linearly to both terms of \eqref{eq:bimodal} with $v_1 = \sigmar^2$ and $v_2 = \ell^2$ yields \eqref{eq:smoothed_J}.
Rescaling by the effective tracking width $\tilde{\sigma}_r = \sqrt{\sigmar^2 + 2\sigma^2} = \sigmar\sqrt{1+2s^2}$ maps $(\Delta, \rho, \kappa)$ to $(\tilde{\Delta}_s, \rho_s, \kappa_s)$ where $\tilde{\Delta}_s = \Delta/\sqrt{1+2s^2}$, $\rho_s = \sqrt{(\rho^2+2s^2)/(1+2s^2)}$, and $\kappa_s = \kappa\rho/\rho_s$.
Applying Proposition~\ref{prop:bifurcation} to $J_\sigma$ gives the exact unimodality condition \eqref{eq:s_star_general}.
When $\rho = \kappa = 1$, $\rho_s = 1$ and $\kappa_s = 1$ for all $s \ge 0$, so $\Delta/\sqrt{1+2s^2} \le \sqrt{2} \iff s \ge \frac{1}{2}\sqrt{\Delta^2 - 2}$.
\end{proof}

\begin{proof}[Proof of Equation~\eqref{eq:stein}]
By dominated convergence for smooth $J$ with polynomially bounded gradient, $\nabla_p \E_\varepsilon[J(p+\varepsilon)] = \E_\varepsilon[\nabla J(p+\varepsilon)]$.
Applying integration by parts (Stein's lemma) to $h(\varepsilon) = J(p+\varepsilon)$ under $\varepsilon \sim \N(0, \sigma^2 I)$ yields $\E_\varepsilon[\nabla_\varepsilon J(p+\varepsilon)] = \sigma^{-2}\E_\varepsilon[\varepsilon J(p+\varepsilon)]$.
Since $\nabla_\varepsilon J(p+\varepsilon) = \nabla_p J(p+\varepsilon)$, the three expressions in \eqref{eq:stein} are identical.
\end{proof}

\begin{proof}[Proof of Lemma~\ref{lem:collapse}]
Write $\varepsilon \sim \N(0,I)$ and differentiate under the expectation (bounded derivatives): $\partial_{\sigma_i}\E[J(x+\sigma\odot\varepsilon)] = \E[\varepsilon_i\,\partial_{x_i}J(x+\sigma\odot\varepsilon)]$. Stein's lemma in the coordinate $\varepsilon_i$, $\E[\varepsilon_i h(\varepsilon)] = \E[\partial_{\varepsilon_i}h(\varepsilon)]$, with $h = \partial_{x_i}J(x+\sigma\odot\varepsilon)$ gives $\sigma_i\,\E[\partial^2_{x_i}J(x+\sigma\odot\varepsilon)] = \sigma_i\,\partial^2_{x_i}J_\sigma(x)$; this is the heat equation in $\sigma_i^2/2$.
At a nondegenerate local maximum the Hessian of $J_\sigma$ is negative definite, so every diagonal entry is negative and $\partial_{\sigma_i}J_\sigma < 0$: the reparameterized $\sigma$-gradient points down.
Adding $\beta\sum_i\log\sigma_i$ adds $\beta/\sigma_i$ to that gradient; since $\sigma_i\,\partial^2_{x_i}J_\sigma \to 0$ as $\sigma_i \to 0$, the sum is positive for small $\sigma_i$, so an entropy bonus prevents collapse to zero but sets the equilibrium by $\beta$, not by $s^*$.
For the bimodal objective with $\rho = 1$, the trap exists for all $s < s^*$ (\cref{prop:smoothing}, $\Delta/\sqrt{1+2s^2}$ decreasing in $s$, $\rho_s = 1$, $\kappa_s = \kappa$), so lowering $s$ keeps it a trap.
Numerically, $\partial_s J_s < 0$ at all $74{,}010$ tracking-side maxima on a grid $\rho \in [0.5,3]$, $\kappa \in [0.25,10]$, $\Delta \le 8$, $s \le 3$, and the identity matches finite differences to $7\times10^{-7}$; numerical checks are in the supplementary code.
\end{proof}

\subsection{Proof of Theorem~\ref{thm:mass_rho1} (Mass Rule, Equal Widths)}
\label{app:proof_mass}

\begin{proof}
\emph{Reduction.} With $\ell = \sigmar$, \eqref{eq:smoothed_J} reads $J_\sigma(x) = c_\sigma w\,[e^{-x^2/v} + \kappa e^{-(x-\deff)^2/v}]$ with $v = \sigmar^2 + 2\sigma^2$ and $c_\sigma = \sigmar/\sqrt{v} > 0$. In $u = x/\sqrt{v}$, $J_\sigma \propto g(u) \coloneqq e^{-u^2} + \kappa e^{-(u-D)^2}$ with $D = \deff/\sqrt{v}$, and the raw midpoint $x = \deff/2$ maps to $u = m \coloneqq D/2$ for every $\sigma$. Positive rescalings of $x$ and of time do not change flow lines, so it suffices to study $g$.

\emph{Reflection.} For $t > 0$,
\[
  g(m+t) - g(m-t) = (\kappa - 1)\big(e^{-(t-m)^2} - e^{-(t+m)^2}\big),
\]
and the bracket is positive because $|t - m| < t + m$. Also $g'(m) = -2m e^{-m^2} + 2\kappa m e^{-m^2} = 2m(\kappa - 1)e^{-m^2}$. So for $\kappa > 1$ the flow velocity at the midpoint is strictly positive at every noise level, and no trajectory in $\{x > \deff/2\}$ can reach the midpoint; $\kappa < 1$ is symmetric. For discrete ascent $x \mapsto T(x) = x + \eta J_\sigma'(x)$ with $\eta \sup|J_\sigma''| < 1$, $T$ is strictly increasing, so $x > \deff/2$ implies $T(x) > T(\deff/2) > \deff/2$.

\emph{Critical points and $\Delta^*(1,\kappa)$.} All critical points lie in $(0, D)$ (\cref{app:proof_bifurcation}). There $g'(u) = 0$ iff $\varphi(u) = \ln\kappa$, with
\[
  \varphi(u) = \ln\frac{u}{D-u} + D(D - 2u), \qquad \operatorname{sign} g'(u) = \operatorname{sign}\big(\ln\kappa - \varphi(u)\big).
\]
$\varphi$ is odd about $m$ ($\varphi(m+t) = -\varphi(m-t)$), $\varphi \to \mp\infty$ at $0$ and $D$, and $\varphi'(u) = D\,[1/(u(D-u)) - 2]$. If $D \le \sqrt{2}$, $\varphi$ is increasing and $g$ has one critical point. If $D > \sqrt{2}$, $\varphi$ increases on $(0, m - r]$, decreases on $[m - r, m + r]$ and increases on $[m + r, D)$, with $r = \sqrt{m^2 - 1/2}$. Take $\kappa > 1$. On $(m, D)$, $\varphi$ starts at $0$, stays negative down to $\varphi(m + r) < 0$ and then increases to $+\infty$, so it crosses $\ln\kappa > 0$ exactly once, and $g'$ changes sign from $+$ to $-$ there: a unique local maximum, the task peak. On $(0, m)$, $\varphi$ peaks at $\psi(D) \coloneqq \varphi(m - r) = 4mr - 2\,\mathrm{artanh}(r/m)$, so $g$ has a second (tracking) maximum iff $\psi(D) > \ln\kappa$. Since $\psi(\sqrt{2}) = 0$ and $d\psi/dm = (8m^2 - 4)/r > 0$, the bimodal set is exactly $D > \Delta^*(1,\kappa)$ with $\psi(\Delta^*) = |\ln\kappa|$, which also shows $\Delta^*(1,\kappa) = \Delta^*(1,1/\kappa)$. The case $\kappa < 1$ follows from the reflection $u \mapsto D - u$, which swaps the two terms and replaces $\kappa$ by $1/\kappa$.

\emph{Endpoint.} At a unimodal noise level the unique maximum is the global one, which by the reflection step lies in $H = \{x : (x - \deff/2)(\kappa - 1) > 0\}$; a flow from $x = 0$ converges to it and therefore enters $H$ in finite time (for $\kappa < 1$, $x = 0$ is already in $H$). By the reflection step it never leaves $H$, and at $\sigma = 0$ it converges to the unique critical point of $J$ in $H$.
\end{proof}

Numerical check: the implicit equation for $\Delta^*(1,\kappa)$ matches brute-force mode counting to $10^{-8}$ and \cref{app:delta_table} to three decimals, and $140/140$ gradient flows from $x = 0$ (seven values of $\kappa \in [0.5, 4]$, five $\deff$, monotone, geometric, re-heating and random schedules) end on the side predicted by $\operatorname{sign}(\kappa - 1)$.
For \cref{rem:mass}, annealing on the grid $\rho \in \{0.5, 1, 2\}$, $\kappa \in \{0.5, 0.8, 1.25, 2, 4\}$, $\Delta \in \{2, 3, 4\}$ gives $39$ bimodal configurations; $5$ lie on the tie line $\kappa\rho = 1$, and $33$ of the other $34$ end on the side predicted by $\kappa\rho$ (including all $14$ with $\rho = 1$); the only exception is $\rho = 2$, $\kappa = 0.8$, $\Delta = 3$. Numerical checks are in the supplementary code.

\begin{table}[ht]
\centering
\caption{\textbf{Numerically verified bifurcation thresholds $\Delta^*(\rho, \kappa)$} (scale-invariant to $10^{-9}$ across $\sigmar \in \{0.1, 0.2, 0.4\}$; numerical checks are in the supplementary code). Symmetric exact value $\sqrt{2} \approx 1.414$ is bolded.}
\label{app:delta_table}
\vskip 0.06in
\begin{tabular}{@{}lcccc@{}}
\toprule
$\rho \;\backslash\; \kappa$ & $0.5$ & $1.0$ & $2.0$ & $4.0$ \\
\midrule
$0.5$ & 0.905 & 1.043 & 1.149 & 1.240 \\
$1.0$ & 1.858 & \textbf{1.414} & 1.858 & 2.108 \\
$2.0$ & 2.298 & 2.086 & 1.810 & 3.312 \\
\bottomrule
\end{tabular}
\end{table}

\subsection{Proof of Theorem~\ref{thm:wm} (Coverage-Limited World-Model Smoothing)}
\label{app:proof_wm}

\begin{proof}
Given $y_i = f(x_i + \xi_i)$ with unobserved $\xi_i \sim \N(0, \sigdata^2 I)$, the conditional expectation given observed input $x$ is
\[
  \bar{f}_{\sigdata}(x) = \E[y \mid x] = \int f(x + \xi)\,\N(\xi; 0, \sigdata^2 I)\,d\xi = (f * K_{\sigdata})(x).
\]
For the Nadaraya--Watson estimator $\hat{f}_{n,h_0}(x) = \frac{\frac{1}{n}\sum_i K_{h_0}(x-x_i) y_i}{\frac{1}{n}\sum_i K_{h_0}(x-x_i)}$ with Gaussian kernel $K_{h_0}(u) \propto \exp(-\|u\|^2 / (2h_0^2))$, the population ratio as $n\to\infty$ is
\[
  m_{h_0}(x) = \frac{\int K_{h_0}(x-z)\,p(z)\,\bar{f}_{\sigdata}(z)\,dz}{\int K_{h_0}(x-z)\,p(z)\,dz}
  = \E_{Z \sim q_{x,h_0}}\!\left[\bar{f}_{\sigdata}(Z)\right],
\]
where $q_{x,h_0}(z) \propto K_{h_0}(x-z)\,p(z)$.
Since $\nabla_x \log K_{h_0}(x-z) = -(x-z)/h_0^2$, differentiating $m_{h_0}(x)$ with respect to $x$ gives
\[
  \nabla m_{h_0}(x) = \frac{1}{h_0^2}\,\mathrm{Cov}_{q_{x,h_0}}\!\big(Z - x,\, \bar{f}_{\sigdata}(Z)\big).
\]
Expanding $\bar{f}_{\sigdata}(x+u) = \bar{f}_{\sigdata}(x) + u^\top \nabla\bar{f}_{\sigdata}(x) + \frac{1}{2}u^\top H_{\bar{f}}(x)u + O(\|u\|^3)$ and $p(x+u) = p(x)(1 + u^\top \nabla\log p(x) + O(\|u\|^2))$ under $u = Z - x$ yields:
(a) when $p$ is constant over a neighbourhood of several $h_0$ around $x$, $m_{h_0}(x) = (K_{h_0} * \bar{f}_{\sigdata})(x) = (f * K_{\sqrt{\sigdata^2 + h_0^2}})(x)$ by closure of Gaussians under convolution, so $\nabla m_{h_0}(x) = \nabla(f * K_{\heff})(x)$ with $\heff = \sqrt{\sigdata^2 + h_0^2}$;
(b) in general, writing $\log p(x+u) = \log p(x) + u^\top \nabla\log p(x) + O(\|u\|^2)$, the tilted weight $q_{x,h_0}$ is Gaussian up to higher-order terms, with the mean of $Z-x$ shifted to $h_0^2\nabla\log p(x) + O(h_0^4)$ and covariance $h_0^2 I + O(h_0^4)$. Hence $m_{h_0}(x) = (f * K_{\heff})(x) + h_0^2\,\nabla\log p(x)^\top \nabla(f*K_{\heff})(x) + O(h_0^4)$, and differentiating in $x$ gives the density-gradient bias term in \eqref{eq:nw_grad_bias}.

For finite sample size $n$, standard nonparametric derivative-estimation asymptotics show that the variance of $\nabla \hat{f}_{n,h_0}(x)$ scales as
\[
  \mathrm{Var}\!\left(\nabla \hat{f}_{n,h_0}(x)\right) = \Theta\!\left(\frac{\mathrm{Var}(y \mid x)}{n\,p(x)\,h_0^{d+2}}\right),
\]
giving statistical error $O(1/\sqrt{n p(x) h_0^{d+2}})$ inside support ($p(x) \ge p_{\min} > 0$); this asymptotic requires $n\,p(x)\,h_0^{d} \to \infty$ and says nothing off support, which part~(ii) handles directly.

\emph{Part (ii) (two-point bound off support).}
Fix $x$ with $\mathrm{dist}(x,S) = \delta > 0$, a unit vector $e$, and a cutoff $\psi(r) = 1$ for $r \le 1$, $\psi(r) = 1 - (3u^2 - 2u^3)$ with $u = r - 1$ for $1 < r < 2$, $\psi(r) = 0$ for $r \ge 2$.
Take $f_0 \equiv 0$ and $f_1(z) = \frac{L}{3}\,e^\top(z-x)\,\psi\big(\|z-x\|/(\delta/4)\big)$, supported in $B(x,\delta/2)$.
Writing $z - x = (\delta/4)\,s\,v$ with $\|v\| = 1$, $\|\nabla f_1\| \le \frac{L}{3}\max_{s}(\psi(s) + s|\psi'(s)|) = \frac{L}{3}\cdot 2.75 < L$, so both are $L$-Lipschitz and bounded.
\textit{Data.} Each sample has $x_i \in S$, so $x_i + \xi_i \in B(x,\delta/2)$ requires $\|\xi_i\| \ge \delta/2$; outside that event $y_i$ is the same under $f_0$ and $f_1$. Hence the two $n$-sample laws have total variation at most $n\tau$ with $\tau = \mathbb{P}(\|\xi\| > \delta/4) \ge \mathbb{P}(\|\xi\| \ge \delta/2)$.
\textit{Targets.} $\nabla\bar f_{0}(x) = 0$, and $\nabla\bar f_{1}(x) = \E[\nabla f_1(x+\xi)]$ with $\nabla f_1(x+\xi) = \frac{L}{3}e$ on $\{\|\xi\| \le \delta/4\}$ and $\|\nabla f_1\| \le L$ otherwise, so $\|\nabla\bar f_{1}(x)\| \ge \frac{L}{3}(1-\tau) - L\tau = \frac{L}{3}(1 - 4\tau)$.
\textit{Le Cam.} For any estimator $\hat g$, $\E_0\|\hat g - \nabla\bar f_0\| + \E_1\|\hat g - \nabla\bar f_1\| \ge \|\nabla\bar f_1(x) - \nabla\bar f_0(x)\|\,(1 - \mathrm{TV}) \ge \frac{L}{3}(1-4\tau)(1-n\tau)$ by the triangle inequality under the overlap of the two laws, so the larger of the two errors is at least $\frac{L}{6}(1-4\tau)(1-n\tau)$.
For $\delta/4 \ge \sigdata\sqrt d$, Gaussian concentration gives $\tau \le \exp(-(\delta/4 - \sigdata\sqrt d)^2/(2\sigdata^2))$; with $\sigdata = 0$, $\tau = 0$.
The bound holds for every estimator, the NW regressor and any network included: off support the data are, up to $n\tau$, the same for $f_0$ and $f_1$, so the returned gradient is fixed by the inductive bias.
A Monte Carlo check of the Lipschitz constant and of $\|\nabla\bar f_1(x)\| \ge \frac{L}{3}(1-4\tau)$ for $d \in \{1,2,5\}$, $\delta/\sigdata \in \{4,8,16,32\}$ passes in all $12$ cases; numerical checks are in the supplementary code.

\emph{Part (iii).} For the 1D contact wall $f(z) = \max(0, z)$ at $z = x + u_{\mathrm{cmd}}$:
\[
  \bar{f}_{\sigdata}(z) = \E[\max(0, z+\xi)] = z\,\Phi\!\left(\frac{z}{\sigdata}\right) + \sigdata\,\phi\!\left(\frac{z}{\sigdata}\right),
\]
where $\Phi, \phi$ are the standard normal CDF and PDF. At $z=0$, $\bar{f}_{\sigdata}(0) = \sigdata/\sqrt{2\pi} > 0$. Since $\bar{f}_{\sigdata}(z)$ is strictly increasing with $\lim_{z\to-\infty}\bar{f}_{\sigdata}(z)=0$, any target $y^* \in (0, \sigdata/\sqrt{2\pi})$ uniquely solves $\bar{f}_{\sigdata}(u^*) = y^*$ at a strictly negative command $u^* < 0$, for which the true deterministic dynamics gives $f(0, u^*) = \max(0, u^*) = 0 \ne y^*$.
\end{proof}

\subsection{Proof of Proposition~\ref{prop:rsi} (Reset Mismatch vs.\ Gradient-Chain Sensitivity)}
\label{app:proof_rsi}

\begin{proof}
\textbf{Part 1 (ZO distribution mismatch).}
Consider a horizon-$L$ deterministic-core chain task where the reference trajectory $\mathcal{R} = \{s_0^{\mathrm{ref}}, \dots, s_L^{\mathrm{ref}}\}$ reaches a terminal reward region $B_\epsilon(s_L^{\mathrm{ref}})$ only if the agent remains within an $\epsilon$-tube around $s_t^{\mathrm{ref}}$ at every step $t = 0, \dots, L-1$.
Aggregate states into the cells $B_t = B_\epsilon(s_t^{\mathrm{ref}})$. Under an initial exploratory Gaussian policy $\pi_0$, let $q_t = \mathbb{P}_{\pi_0}(s_{t+1} \in B_{t+1} \mid s_t \in B_t) \le q < 1$.
When episodes start from $\rho_0 = \delta_{s_0^{\mathrm{ref}}}$, reaching $B_L$ requires $L$ consecutive in-tube steps, which happens with probability at most $q^L$ per episode; the number of episodes before the first visit to $B_L$ is therefore geometric with mean at least $q^{-L}$, and a ZO estimator receives no task signal before that visit.
Moreover, $\rho_0$ puts no mass on $B_t$ for $t\ge 1$, while $d^{\pi^*}_{\rho_0}(B_t) \ge (1-\gamma)\gamma^t > 0$, so the distribution-mismatch coefficient $\|d^{\pi^*}_{\rho_0}/\rho_0\|_\infty$ in the policy-gradient bounds of \citet{agarwal2021theory} is unbounded.
In contrast, uniform Reference State Initialization (RSI) uses $\mu_{\mathrm{RSI}} = \frac{1}{L+1}\sum_{t=0}^L \delta_{s_t^{\mathrm{ref}}}$, so $\mu_{\mathrm{RSI}}(B_t) = (L+1)^{-1}$ for all $t$; since any normalized occupancy measure is at most $1$ on each cell, $\|d^{\pi^*}_{\rho_0}/\mu_{\mathrm{RSI}}\|_\infty \le L+1$ on the cells $B_0,\dots,B_L$ (assuming $\pi^*$ stays in the tube).

\textbf{Part 2 (FO: local signal and sensitivity bound).}
With $r_{\mathrm{track}}(s) = \exp(-\|s - s^{\mathrm{ref}}\|^2/\sigmar^2)$ and $s_1 = f(s_0,a_0)$,
\[
  \frac{\partial r_{\mathrm{track}}(s_1)}{\partial a_0}
  = -\frac{2}{\sigmar^2}\,e^{-\|s_1 - s_1^{\mathrm{ref}}\|^2/\sigmar^2}\,(s_1 - s_1^{\mathrm{ref}})^\top \frac{\partial f}{\partial a_0},
\]
which is nonzero exactly when $(s_1 - s_1^{\mathrm{ref}})^\top \partial f/\partial a_0 \ne 0$; no visit to the terminal region is needed.
For the window objective $J_H = \sum_{t=0}^{H-1}\gamma^t r(s_t) + \gamma^H V_\psi(s_H)$ with deterministic $a_t = \pi_\theta(s_t)$, let $A_t = \partial f/\partial s_t + (\partial f/\partial a_t)(\partial\pi_\theta/\partial s_t)$ and $D_t = \mathrm{d}s_t/\mathrm{d}\theta$. Then $D_0 = 0$ and
\[
  D_{t+1} = A_t D_t + \frac{\partial f}{\partial a_t}\frac{\partial\pi_\theta}{\partial\theta}(s_t),
  \qquad\text{so}\qquad \|D_{t+1}\| \le \bar\lambda\|D_t\| + L_aL_\theta,
\]
and by induction $\|D_t\| \le L_aL_\theta G_t$ with $G_t = \sum_{k=0}^{t-1}\bar\lambda^k = (\bar\lambda^t - 1)/(\bar\lambda - 1)$.
Since $\nabla_\theta J_H = \sum_{t=1}^{H-1}\gamma^t \nabla r(s_t)^\top D_t + \gamma^H \nabla V_\psi(s_H)^\top D_H$,
\[
  \|\nabla_\theta J_H\| \le L_aL_\theta\Big(L_r\sum_{t=1}^{H-1}\gamma^t G_t + \gamma^H L_V G_H\Big),
  \qquad
  \|\nabla_\theta J_H[V_\psi] - \nabla_\theta J_H[V]\| \le \gamma^H\epsilon_V L_aL_\theta G_H,
\]
where $L_r$ and $L_V$ bound $\|\nabla r\|$ and $\|\nabla V_\psi\|$, and $\epsilon_V \ge \|\nabla V_\psi(s_H) - \nabla V(s_H)\|$.
\textit{Tightness.} In 1D with $A_t = \bar\lambda$, $\partial f/\partial a = L_a$, $\partial\pi_\theta/\partial\theta = L_\theta$, $\nabla r = L_r$, $\nabla V_\psi = L_V$ all positive, every inequality above is an equality, as in \citet[App.~A.6]{ma2024transformer}. For $\gamma\bar\lambda > 1$ both bounds are therefore $\Theta((\gamma\bar\lambda)^H)$ in the worst case: a fixed critic error is amplified exponentially in the window length, which is why windows must be short and re-anchored near $\mathcal{R}$ (reference-seeded starts or in-rollout anchoring).
Numerically, the gradient-norm bound holds in $300/300$ random linear instances (state dim.\ $1$--$4$, $H \le 24$) and is met with equality in the 1D case (supplementary code).
\end{proof}

\section{Experimental Protocols}
\label{app:protocols}

\subsection{Low-Dimensional Tasks and Channel Protocols}

\begin{itemize}
  \item \textbf{Tracking reward}: $r_{\mathrm{track}} = \exp(-\|q_t - q^{\mathrm{ref}}_t\|^2/\sigmar^2)$ on joint positions (CartPole: cart position and wrapped pole angle, $\sigmar=1$); the combined reward is $r_{\mathrm{task}} + w\,r_{\mathrm{track}}$ with $w=1$. Policies observe the reference phase $t/T$.
  \item \textbf{Channel toggles}: RSI resets episodes to uniformly sampled reference states; SHAC anchoring resets rollouts that deviate from the reference by more than $1.5\sigmar$; in world models, coverage (Cov) mixes $25\%$ reference transitions (8-step chunks generated around the reference with action noise: a single noise-free reference is a measure-zero curve in state--action space, and the noise widens it into a tube with positive density, which \cref{thm:wm}(i) needs for the model to learn local slopes off the reference) into world-model batches; reference-seeded imagination draws $50\%$ of imagination start states from these chunks.
  \item \textbf{Effective bandwidth $\heff$}: On the 1D wall, fitted against exact bundled dynamics $f*K_h$ by grid search over log-spaced $h$: 41 points in $[10^{-2}, 1]$ for \cref{tab:h2_wall}, so $0.010$ is the grid floor, and 121 points in $[10^{-3}, 1]$ for the re-check of hidden-noise smoothing.
  \item \textbf{Training budgets (CartPole)}: PPO $29.5$M environment steps; SHAC $2400$ epochs with 64 actors and a 32-step window; WM-FO $120$ outer iterations (64 environments $\times$ 32 steps each, plus 400 world-model pre-training steps).
  \item \textbf{Estimator comparison (\cref{tab:estimators})}: the pathwise and REINFORCE agents are trained separately, with the same world-model and critic architectures, training procedure, and paired seeds; REINFORCE follows the DreamerV3 recipe ($\lambda$-returns minus a baseline, percentile return normalization, entropy coefficient $3\times10^{-4}$). The actor learning rate ($1.5\times10^{-3}$) was selected on the full-channel CartPole cell from $\{5\times10^{-4}, 1.5\times10^{-3}, 4.5\times10^{-3}, 1.35\times10^{-2}\}$; 120 outer iterations. A seed passes if its mean task return exceeds $0.3\,R_{\mathrm{ref}}$ (CartPole $192.3$, BallInCup $291$, Pendulum $281.7$). Statistics pair cells by task and seed (stratified sign-flip permutation test, tasks weighted equally).
  \item \textbf{Success criteria (100 deterministic episodes from the default start distribution)}: a seed passes if mean task return exceeds $200$ (CartPole, \cref{tab:h1_ablation}; \cref{tab:estimators} uses $0.3\,R_{\mathrm{ref}}$, above).
\end{itemize}

\subsection{Pendulum Protocol}
\label{app:pendulum_protocol}
The policy is a 22-parameter gated feedforward+PD torque-limited swing-up ($u_{\max}=0.4\,mgl$, $T=250$). The reference swings up cleanly for 3.5\,s and is then smoothly biased to $\pi+\delta_{\mathrm{bias}}$ over the final 1.5\,s, with $\delta_{\mathrm{bias}}\in[0.05,0.40]$\,rad, below the torque hold limit $\arcsin(0.4)=0.412$\,rad.
For every cell we build the 41-point dynamically feasible hold-angle profile $p_\phi$, fit the two-Gaussian model \eqref{eq:bimodal} ($R^2\ge 0.94$ in all 108 cells), and substitute the measured $(\hat{\rho},\hat{\kappa})$ into our solver to obtain $\Dpred$ and $\spred$.
Deterministic FO (\textbf{D}, Adam), noisy FO (\textbf{N}, 512 antithetic pairs) and ZO (\textbf{Z}, shared noise $\varepsilon$) start from $\ptrack + 0.05\,\N(0,I)$ with 10 seeds each; endpoints are classified as tracking-trapped (\textbf{T}), task-completing (\textbf{S}), or fallen/overshot (\textbf{O}).
Noise is reported in task-angle units $\hat{s}$. C1--C7 form the development set; H1--H4 were measured afterwards with frozen decision rules (\cref{tab:h3_boundaries}).
Of the six trapped cells in the noise test, two (C2 at $\delta_{\mathrm{bias}}=0.25$, C1 at $0.35$) were run in a pre-check before the decision rules were frozen; the other four are the \emph{unseen cells}.

\section{Additional Experimental Results}
\label{app:extra_results}

\subsection{CartPole simulator controls}
\begin{table}[H]
\centering
\caption{\textbf{Reference-channel ablation.} Passing / run seeds (IQM task return). Within each method, cells differ only in the marked channels and share code and hyperparameters. Rew: tracking reward; RSI: reference state initialization; Anc: anchoring (SHAC only). ``---'': not applicable.}
\label{tab:h1_ablation}
\vskip 0.06in
\begin{tabular}{@{}lcccl@{}}
\toprule
& \multicolumn{3}{c}{\textbf{Active Channels}} & \textbf{CartPole Sparse} \\
\cmidrule(lr){2-4}\cmidrule(lr){5-5}
\textbf{Method} & Rew & RSI & Anc & Pass (IQM) \\
\midrule
PPO & $\checkmark$ & $\times$ & --- & 0/3 (6.1) \\
PPO & $\checkmark$ & $\checkmark$ & --- & 3/3 (658.6) \\
PPO & $\times$ & $\checkmark$ & --- & 3/3 (750.4) \\
PPO & $\times$ & $\times$ & --- & 0/3 (0.0) \\
\midrule
SHAC & $\checkmark$ & $\times$ & $\times$ & 0/3 (39.1) \\
SHAC & $\checkmark$ & $\checkmark$ & $\times$ & 2/3 (517.3) \\
SHAC & $\checkmark$ & $\times$ & $\checkmark$ & 2/3 (268.0) \\
SHAC & $\checkmark$ & $\checkmark$ & $\checkmark$ & 2/3 (378.8) \\
\bottomrule
\end{tabular}
\vskip -0.05in
\end{table}
\subsection{Tables for the Exact Tests}

\begin{table}[H]
\centering
\caption{\textbf{Bifurcation verification across 11 pendulum configurations.} C1--C7 form the development set; H1--H4 are \emph{pre-registered held-out} configurations measured afterwards with frozen decision rules. C2/C1/H1/C3 test the scale-invariant ratio law ($\sigmar = \ell$ scaled $2\times$); C4/H2/H4/C5 vary shape $\rho$; C6/H3/C7 vary weight $\kappa$. $\Dobs$ uses 10 seeds per cell. The seven measured values with $\hat{\kappa}>1$ ($1.16$--$1.54\,\Dpred$) lie in the rising part of the trapped-fraction curve (\cref{app:dimsweep}); H4 and C5 never reach half trapped on the grid, so only lower bounds are given. The pre-registered held-out test ($\Dobs \ge 0.95\,\Dpred$) passes $4/4$: H1--H3 by their measured values and H4 by its lower bound ($>1.62\,\Dpred$). C4, C6: see footnotes.}
\label{tab:h3_boundaries}
\vskip 0.06in
{%
\begin{tabular}{@{}lcccccc@{}}
\toprule
\textbf{Cfg} & $(\sigmar, \ell, A)$ & $\hat{\rho}_{\mathrm{med}}$ & $\hat{\kappa}_{\mathrm{med}}$ & $\Dpred$ & $\Dobs$ & $\Dobs/\Dpred$ \\
\midrule
C2 & $(0.075, 0.075, 0.549)$ & 0.904 & 1.921 & 1.731 & 2.015 & 1.16 \\
C1 & $(0.100, 0.100, 0.549)$ & 0.911 & 2.011 & 1.756 & 2.354 & 1.34 \\
H1 & $(0.125, 0.125, 0.549)$ & 0.917 & 2.059 & 1.772 & 2.402 & 1.36 \\
C3 & $(0.150, 0.150, 0.549)$ & 0.933 & 2.101 & 1.799 & 2.220 & 1.23 \\
\midrule
C4 & $(0.100, 0.050, 0.549)$ & 0.512 & 1.786 & 1.154 & ---$^{\mathrm{a}}$ & --- \\
H2 & $(0.100, 0.075, 0.549)$ & 0.706 & 1.933 & 1.471 & 1.722 & 1.17 \\
H4 & $(0.100, 0.150, 0.549)$ & 1.326 & 2.064 & 2.185 & $>3.53$ & $>1.62$ \\
C5 & $(0.100, 0.200, 0.549)$ & 1.763 & 2.091 & 2.427 & $>3.53$ & $>1.45$ \\
\midrule
C6 & $(0.100, 0.100, 0.183)$ & 0.911 & 0.670 & 1.639 & 0.555$^{\mathrm{b}}$ & 0.34$^{\mathrm{b}}$ \\
H3 & $(0.100, 0.100, 1.098)$ & 0.907 & 4.011 & 1.965 & 2.419 & 1.23 \\
C7 & $(0.100, 0.100, 1.650)$ & 0.911 & 6.034 & 2.080 & 3.206 & 1.54 \\
\bottomrule
\end{tabular}%
}
\vskip 2pt
\raggedright\scriptsize $^{\mathrm{a}}$C4 transition falls below $\delta=0.15$, where more than 3/10 seeds fall or overshoot (O); all $\delta\ge 0.15$ are 100\% T. $^{\mathrm{b}}$C6 has $\hat{\kappa}<1$ so the unimodal global maximum already lies on T; under both noisy FO and ZO, 0/10 seeds solve the task at each of 7 noise levels on both $\hat\kappa\hat\rho<1$ cells (0/140 per estimator; 0/280 total).
\vskip -0.05in
\end{table}

\textbf{Cosine task-reward control.}
Replacing the narrow Gaussian task reward with a broad cosine reward $1 + \cos(\theta - \pi)$ costs only $2.2\%$ of the task reward at $\delta_{\mathrm{bias}} = 0.30$\,rad, so $J(\ptrack) > J(\ptask)$ and the tracking anchor becomes the global optimum ($10/10$ T) rather than a local trap.

\begin{table}[H]
\centering
\caption{\textbf{1D contact-wall verification of coverage-limited smoothing.} Medians across 5 seeds ($N=20{,}000$; the hidden-noise result was confirmed on independent seeds and a 121-point grid). \emph{Left:} Effective bandwidth $\heff$ under Model-Hidden (Hid) vs.\ Model-Obs (Obs); $0.010$ is the grid floor. \emph{Right:} OOD/In-coverage MSE ratio and gradient confirmation rates (In/Out) at $\sigdata=0.30$ (and $\sigdata=0$ for Edge).}
\label{tab:h2_wall}
\vskip 0.06in
{%
\begin{tabular}{@{}lccccccccc@{}}
\toprule
& \multicolumn{4}{c}{\textbf{Effective Bandwidth $\heff$ (U)}} & \multicolumn{2}{c}{\textbf{MSE Ratio}} & \multicolumn{3}{c}{\textbf{Confirm.\ In / Out}} \\
\cmidrule(lr){2-5}\cmidrule(lr){6-7}\cmidrule(lr){8-10}
\textbf{Model} & $\sigdata{=}0$ & $0.05$ & $0.15$ & $0.30$ & Gap-C & Edge & Edge ($0$) & Edge ($0.3$) & Gap-L $\Delta$ \\
\midrule
NW (Hid)   & 0.071 & 0.079 & 0.159 & 0.316 & 39.9$\times$ & 598$\times$ & n/a$^{\mathrm{c}}$/0.00 & 1.00/0.54 & 35.4pp$^{\mathrm{a}}$ \\
NW (Obs)   & 0.071 & 0.071 & 0.071 & 0.071 & --- & --- & --- & --- & --- \\
\midrule
ReLU (Hid) & 0.013 & 0.050 & 0.126 & 0.316 & 6.2$\times$  & 405$\times$ & 0.74/0.43 & 1.00/0.65 & 7.8pp \\
ReLU (Obs) & 0.013 & 0.010 & 0.010 & 0.010 & --- & --- & --- & --- & --- \\
\midrule
SiLU (Hid) & 0.056 & 0.079 & 0.141 & 0.316 & 2.0$\times$$^{\mathrm{b}}$ & 90$\times$ & 0.78/0.52 & 1.00/0.93 & 4.7pp \\
SiLU (Obs) & 0.056 & 0.063 & 0.063 & 0.071 & --- & --- & --- & --- & --- \\
\bottomrule
\end{tabular}%
}
\vskip 2pt
\raggedright\scriptsize $^{\mathrm{a}}$NW fails linear-gap control Gap-L because 0th-order kernel slope collapses inside gaps. $^{\mathrm{b}}$SiLU smoothly interpolates across symmetric gap Gap-C ($2.0\times$ at $\sigdata=0.3$; $5.2\times$ at $\sigdata=0$) but still blows up $90\text{--}17{,}261\times$ on one-sided contact extrapolation Edge. Across all four $\sigdata$ values, Edge MSE ratios span $90\text{--}25{,}892\times$ over the three models and MLP Gap-L losses span $1.1\text{--}9.6$\,pp (seed medians; largest single seed $10.3$\,pp). $^{\mathrm{c}}$At $\sigdata=0$ the NW fit is flat almost everywhere inside coverage, so only $30$ in-coverage queries change the reward enough to be scored; we report no rate.
\vskip -0.05in
\end{table}

\newpage
\subsection{Trap Onset Versus the Number of Free Directions}
\label{app:dimsweep}

\textbf{Protocol.}
For five configurations (C1, C3, H1 vary $\sigmar=\ell$; H3, C7 vary $A$) we rerun deterministic FO (Adam, learning rate $10^{-2}$, 1000 steps) on 25 values of $\delta_{\mathrm{bias}} \in [0.10, 0.40]$, from 100 tracking-side starts $\ptrack + 0.05\,\N(0,I)$ and 100 task-side starts $\ptask + 0.05\,\N(0,I)$.
Parameters are restricted to $p = p_0 + Bz$ around the start's own anchor $p_0$. The first column of $B$ is the anchor direction $\ptask - \ptrack$; the remaining $d-1$ columns are random orthonormal directions ($d = 2, 4, 8$, three draws each). At $d = 22$ we use either a random rotation of the full space (three draws) or the identity (native coordinates, the setting of \cref{sec:exp_h3}).
A cell is used only if at least half of the task-side starts finish at the task (S).
The onset $\Delta_{\mathrm{on}}$ is where the tracking-side trapped fraction first stays at or above $0.02$, and $\Delta_{50}$ is where it crosses one half (both linearly interpolated).
$\Dpred$ uses the median $(\hat\rho,\hat\kappa)$ over the 25 cells.
Two further configurations (C2, H2, $\ell = 0.075$) are not included: for them the line through the two anchors is not a valid 1D coordinate.

\textbf{Results.}
No start is trapped below $0.85\,\Dpred$ in any of the 70 curves (5 configurations $\times$ 14 subspaces).
On the anchor line ($d=1$) trapping switches on as a step at $0.91$--$0.99\,\Dpred$.
From $d=1$ to native $d=22$ the onset moves up by $0.10$--$0.22$, mostly between $d=2$ and $d=8$, and does not grow further (\cref{fig:h3_phase}b, \cref{tab:dimsweep}).
Beyond the onset the trapped fraction rises smoothly rather than as a step (\cref{fig:h3_phase}c). In native coordinates the five curves rise together up to about $1.3\,\Dpred$ and spread more beyond it, with midpoints $1.31$--$1.59\,\Dpred$.
A random rotation of the parameter space barely moves the onset: the median over three rotations is within $0.06$ of the native value and single draws are within $0.09$. The rotation does change the shape of the rising curve, so the curve above the onset reflects Adam's per-coordinate dynamics rather than the landscape alone.

\begin{table}[H]
\centering
\caption{\textbf{Trap onset $\Delta_{\mathrm{on}}/\Dpred$ by number of free directions $d$}, and the half-trapped point $\Delta_{50}/\Dpred$ in native coordinates. For $d = 2, 4, 8$ and rotated $d=22$: median over three random draws.}
\label{tab:dimsweep}
\vskip 0.06in
{%
\begin{tabular}{@{}lccccccc@{}}
\toprule
\textbf{Cfg} & $d{=}1$ & $2$ & $4$ & $8$ & $22$ rot. & $22$ native & $\Delta_{50}$ native \\
\midrule
C1 & 0.91 & 0.97 & 1.09 & 1.14 & 1.10 & 1.07 & 1.31 \\
C3 & 0.99 & 0.99 & 1.06 & 1.10 & 1.08 & 1.08 & 1.34 \\
H1 & 0.93 & 0.99 & 1.06 & 1.09 & 1.09 & 1.08 & 1.34 \\
H3 & 0.91 & 0.98 & 1.09 & 1.13 & 1.13 & 1.13 & 1.54 \\
C7 & 0.92 & 0.97 & 1.06 & 1.11 & 1.20 & 1.14 & 1.59 \\
\bottomrule
\end{tabular}%
}
\vskip -0.05in
\end{table}

\clearpage

\section{Simulated Humanoid Get-Up on Unitree G1}\label{app:g1}

\subsection{Task, reference data and training}

\textbf{Task.} The 29-actuator MJX model uses 17 capsules and one sphere for contact (mass 33.34\,kg). A controller acts every 20\,ms for 300 steps. The 72-dimensional state contains pelvis and torso IMU heights, gravity vectors in both body frames, joint offsets and velocities, and base velocities; the policy also observes the reference phase. Each action sets clipped joint targets relative to current angles with scale 0.5. Episodes start from a fixed pool of 4,096 settled supine states. The sparse reward is one if the torso and pelvis gravity $z$ components are at most $-0.90$ and $-0.85$ and the IMU height is at least $0.78$\,m, so the return counts upright steps, which need not be consecutive. An episode succeeds with at least 59 upright steps.

\textbf{Reference.} The reference is the deterministic get-up of a separately trained dense-reward PPO expert, which scores 195 from the standard supine pose and 189 on average from perturbed pool starts. A seed passes when its mean return over 100 deterministic episodes reaches $0.3\times195=58.5$. Reference data consist of 25,000 eight-step chunks sampled around the trajectory with state perturbations, command noise of scale 0.20 and execution noise of scale up to 0.25; a further 1,000 chunks form a held-out diagnostic set.

\textbf{Reference channels.} Online data are always collected from supine starts without RSI. With all channels, the reward adds a tracking term ($w=1$, $\sigma_r=2$) built from squared joint, gravity-vector and height discrepancies; half of the imagination starts are drawn from reference chunks; and reference chunks fill 25\% of each model batch. The ablations remove one channel each: tracking, reference starts, or reference data in model training. A final condition removes all three. The phase input is always available.

\textbf{Optimization.} A five-member ensemble of MLPs (512, 512, 256 hidden units, LayerNorm and SiLU) predicts state increments and reward; actor and critic have two 256-unit hidden layers. Learning rates are $3\times10^{-4}$ (model, AdamW), $5\times10^{-4}$ (actor) and $10^{-3}$ (critic), with $\gamma=0.99$. After 4,096 initial environment steps and 400 model updates, each iteration collects $64\times32$ environment steps, updates the model 40 times on eight-step chunks and the actor 30 times on 16-step imagined rollouts (batch 512). Both arms clip log standard deviations to $[-2.5,0.2]$. The pathwise actor differentiates a bootstrapped return without entropy regularization; the REINFORCE actor uses $\lambda=0.95$ returns, a value baseline, percentile return scaling and entropy weight $3\times10^{-4}$. Noise on model queries is 0.15 for the first 336 iterations and is annealed to zero by iteration 480. Agents train for 960 iterations; this budget was chosen on the all-channel condition with separate seeds, because both arms were still improving at 480 iterations (\cref{fig:g1curves}). Each condition uses six paired seeds. Training used NVIDIA A800 GPUs.

\subsection{Get-up behavior and final returns}

\begin{figure}[H]
\centering
\includegraphics[width=\linewidth]{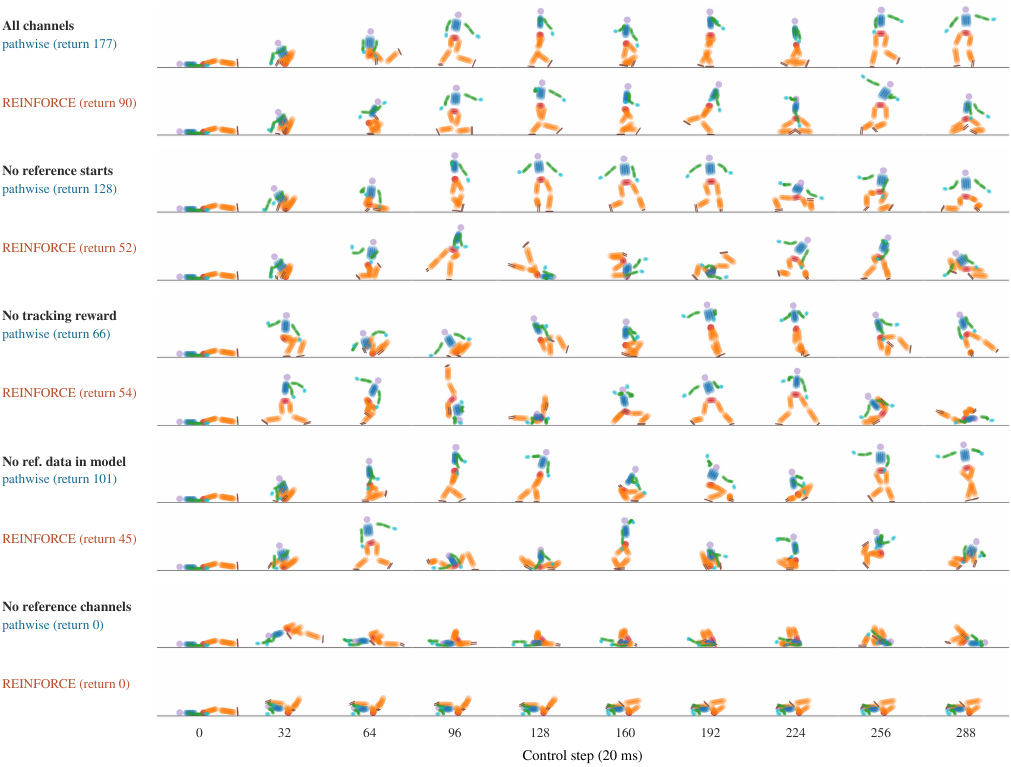}
\caption{\textbf{Unitree G1 get-up behavior by condition.} Each row is one replayed episode (median-return seed, median episode, iteration 960); the return is the number of upright steps out of 300. Frames are from the simulator replay without modification.}\label{fig:g1snap}
\end{figure}

Every 30 iterations we score 100 deterministic episodes from the supine pool without the tracking term. The final checkpoint defines the outcome.
Learning curves appear in \cref{fig:g1curves}. \Cref{fig:g1snap} shows the behavior behind these numbers: for each condition and estimator, the seed with the median final return replays its median evaluation episode. With all channels, the pathwise policy rises by step 96 and remains mostly upright; without reference starts or without reference data in the model, the REINFORCE policy rises but repeatedly falls; with no reference channel, neither policy gets up.

\begin{table}[H]
\centering\caption{Final outcomes at iteration 960. Success is the mean episode success rate. IQM trims one seed from each end. AUC is the mean evaluation score over training divided by 195.}\label{tab:g1outcomes}
\small\setlength{\tabcolsep}{4pt}
\begin{tabular*}{\linewidth}{@{\extracolsep{\fill}}llrrrrr@{}}
\toprule
Reference channels & Arm & Pass & Success (\%) & Mean & IQM & AUC \\
\midrule
None & bp & 0/6 & 0.0 & 0.0 & 0.0 & 0.00 \\
 & rf & 0/6 & 0.0 & 0.0 & 0.0 & 0.00 \\
\addlinespace[2pt]
All & bp & 6/6 & 95.0 & 173.3 & 178.7 & 0.37 \\
 & rf & 6/6 & 82.5 & 96.0 & 96.4 & 0.19 \\
\addlinespace[2pt]
No starts & bp & 6/6 & 83.8 & 119.5 & 121.9 & 0.23 \\
 & rf & 3/6 & 55.5 & 68.3 & 65.8 & 0.12 \\
\addlinespace[2pt]
No tracking & bp & 5/6 & 61.7 & 72.4 & 74.7 & 0.16 \\
 & rf & 3/6 & 46.2 & 57.0 & 56.6 & 0.13 \\
\addlinespace[2pt]
No model data & bp & 6/6 & 81.3 & 93.2 & 97.2 & 0.16 \\
 & rf & 2/6 & 41.2 & 51.0 & 50.2 & 0.08 \\
\bottomrule\end{tabular*}\end{table}

With all channels, the pathwise arm first passed after a median of 405 iterations and REINFORCE after 720, at matched interaction budgets. Scoring each seed by the mean of its last four evaluations instead of the final one changes pass counts by at most one seed per condition and leaves every between-arm ordering unchanged.

\subsection{Paired comparisons}

Each contrast is a within-seed difference averaged over six pairs. One-sided $p$-values enumerate all 64 sign assignments; intervals are 95\% paired bootstrap intervals.

\begin{table}[H]
\centering\caption{Paired differences on Unitree G1. Return is in upright steps; episode success and seed pass rate are in percentage points.}\label{tab:g1contrasts}
\small\setlength{\tabcolsep}{2.6pt}
\begin{tabular*}{\linewidth}{@{\extracolsep{\fill}}lrrrrrrrrr@{}}
\toprule
&\multicolumn{3}{c}{Return}&\multicolumn{3}{c}{Episode success}&\multicolumn{3}{c}{Seed pass rate}\\
Contrast & Diff. & Interval & $p$ & Diff. & Interval & $p$ & Diff. & Interval & $p$ \\
\midrule
None: bp $-$ rf & 0.0 & $[0.0,0.0]$ & 1.000 & 0.0 & $[0.0,0.0]$ & 1.000 & 0.0 & $[0.0,0.0]$ & 1.000 \\
All: bp $-$ rf & 77.3 & $[40.7,112.5]$ & 0.016 & 12.5 & $[0.7,24.8]$ & 0.094 & 0.0 & $[0.0,0.0]$ & 1.000 \\
No starts: bp $-$ rf & 51.2 & $[29.7,71.8]$ & 0.016 & 28.3 & $[8.3,48.7]$ & 0.016 & 50.0 & $[16.7,83.3]$ & 0.125 \\
No tracking: bp $-$ rf & 15.4 & $[-8.5,38.6]$ & 0.141 & 15.5 & $[-8.5,36.7]$ & 0.141 & 33.3 & $[-33.3,83.3]$ & 0.312 \\
No model data: bp $-$ rf & 42.2 & $[23.6,59.9]$ & 0.016 & 40.2 & $[14.0,65.3]$ & 0.047 & 66.7 & $[33.3,100.0]$ & 0.062 \\
All $-$ No model data, bp & 80.1 & $[48.9,110.1]$ & 0.016 & 13.7 & $[0.5,29.0]$ & 0.062 & 0.0 & $[0.0,0.0]$ & 1.000 \\
All $-$ No starts, bp & 53.8 & $[26.1,80.0]$ & 0.016 & 11.2 & $[-0.5,23.3]$ & 0.125 & 0.0 & $[0.0,0.0]$ & 1.000 \\
All $-$ No tracking, bp & 100.9 & $[60.1,132.1]$ & 0.016 & 33.3 & $[9.5,55.7]$ & 0.031 & 16.7 & $[0.0,50.0]$ & 0.500 \\
All $-$ No model data, rf & 45.0 & $[18.0,73.2]$ & 0.031 & 41.3 & $[7.7,70.8]$ & 0.062 & 66.7 & $[33.3,100.0]$ & 0.062 \\
All $-$ No starts, rf & 27.7 & $[13.6,42.4]$ & 0.016 & 27.0 & $[4.3,48.0]$ & 0.062 & 50.0 & $[16.7,83.3]$ & 0.125 \\
All $-$ No tracking, rf & 39.0 & $[25.4,52.6]$ & 0.016 & 36.3 & $[25.5,47.0]$ & 0.016 & 50.0 & $[16.7,83.3]$ & 0.125 \\
\bottomrule\end{tabular*}\end{table}

\textbf{Returns vs.\ pass rates.} In relative terms, removing reference starts lowers both arms' mean returns by roughly $30\%$ (bp $173.3 \to 119.5$, $-31\%$; rf $96.0 \to 68.3$, $-29\%$), and removing model reference data lowers both by $46\%$--$47\%$. Because pathwise agents start much higher above the $58.5$ pass threshold than REINFORCE agents, similar proportional drops leave pathwise agents above threshold while pushing REINFORCE below it. \Cref{prop:rsi}(i) concerns first reaching the reward, which episode success reflects more directly than mean return: removing starts lowers episode success by $11.2$ percentage points for pathwise agents versus $27.0$ for REINFORCE, and on CartPole---where both arms start near ceiling ($8/8$, $7/8$)---removing starts leaves $5/8$ versus $0/8$.

\textbf{Across tasks.} Without tracking, pathwise agents pass on 21 of 25 runs across the three low-dimensional tasks and Unitree G1, against 13 of 25 for REINFORCE (equal task weights, difference 30 points, 95\% interval $[2.9,55.6]$, one-sided $p=0.024$). Across CartPole and Unitree G1, the two tasks with an isolated start ablation, removing reference starts lowers REINFORCE from 13 of 14 passing runs to 3 of 14 ($p=0.001$), compared to 14 of 14 to 11 of 14 for pathwise gradients.

\subsection{Model diagnostics}

Prediction error rolls out the ensemble mean for eight steps from each held-out chunk, given its recorded commands, and pools errors normalized by each coordinate's standard deviation. To measure how often imagination reaches reward, we rebuild the mixture of imagination starts from 8,192 online states per checkpoint and the reference chunks, and roll out 4,096 sampled 16-step trajectories per seed. A hit is a trajectory whose predicted reward exceeds 0.5. Hits measure what the reward head predicts, not physical standing, and are uninformative where the reward head is inaccurate (no reference channels).

\begin{table}[H]
\centering\caption{Medians over six seeds. Policy noise at iterations 1, 480 and 960; prediction error (RMSE) and reward-head AUROC on the held-out set; fraction of upright online states; fraction of imagined trajectories with a predicted hit from online and from reference starts. A dash marks conditions without reference starts.}\label{tab:g1mechanism}
\small\setlength{\tabcolsep}{2.6pt}
\begin{tabular*}{\linewidth}{@{\extracolsep{\fill}}llrrrrrrrr@{}}
\toprule
Reference channels & Arm & $\hat\sigma_1$ & $\hat\sigma_{480}$ & $\hat\sigma_{960}$ & RMSE & AUROC & Upright & Online hits & Ref. hits \\
\midrule
None & bp & 0.36 & 0.08 & 0.08 & 1.246 & 0.326 & 0.000 & 0.000 & --- \\
 & rf & 0.37 & 1.22 & 1.22 & 1.296 & 0.531 & 0.000 & 0.000 & --- \\
\addlinespace[2pt]
All & bp & 0.37 & 0.08 & 0.08 & 0.403 & 0.998 & 0.431 & 0.620 & 0.805 \\
 & rf & 0.37 & 1.17 & 1.22 & 0.416 & 0.997 & 0.229 & 0.461 & 0.782 \\
\addlinespace[2pt]
No starts & bp & 0.36 & 0.08 & 0.08 & 0.411 & 0.998 & 0.302 & 0.516 & --- \\
 & rf & 0.37 & 1.22 & 1.22 & 0.428 & 0.996 & 0.138 & 0.305 & --- \\
\addlinespace[2pt]
No tracking & bp & 0.36 & 0.08 & 0.08 & 0.424 & 0.998 & 0.189 & 0.478 & 0.832 \\
 & rf & 0.37 & 1.14 & 1.20 & 0.433 & 0.996 & 0.153 & 0.396 & 0.772 \\
\addlinespace[2pt]
No model data & bp & 0.36 & 0.08 & 0.08 & 0.564 & 0.983 & 0.239 & 0.461 & 0.776 \\
 & rf & 0.37 & 1.22 & 1.22 & 0.666 & 0.975 & 0.136 & 0.289 & 0.711 \\
\bottomrule\end{tabular*}\end{table}

\end{document}